\documentclass{article}

\usepackage{microtype}
\usepackage{graphicx}
\usepackage{booktabs}
\usepackage{hyperref}

\usepackage[preprint]{icml2026}

\usepackage{amsmath,amssymb}
\usepackage{multirow}
\usepackage{array}
\usepackage{enumitem}
\usepackage{tikz}
\usetikzlibrary{arrows.meta,calc,positioning,fit,shapes.geometric}
\usepackage{standalone}

\setlist{itemsep=2pt,topsep=3pt}

\newcommand{\ethosflex}{ETHOS-flex}
\newcommand{\ethost}{ETHOS-t}
\newcommand{\no}{\ensuremath{\varnothing}}

\newcommand{\withci}[2]{{\renewcommand{\arraystretch}{1}\begin{tabular}[t]{@{}c@{}}#1\\[-1pt]{\scriptsize #2}\end{tabular}}}

\icmltitlerunning{ETHOS-flex: Autoregressive Generation of Irregular, Mixed-Type Clinical Event Sequences}

\begin{document}

\twocolumn[
  \icmltitle{\textsf{ETHOS-flex}: Autoregressive Generation of Irregular,\\
    Mixed-Type Clinical Event Sequences}

  \begin{icmlauthorlist}
    \icmlauthor{Patrick Tirler}{imed}
    \icmlauthor{Paul Elbers}{aumc}
    \icmlauthor{Patrick Rockenschaub}{imed}
  \end{icmlauthorlist}

  \icmlaffiliation{imed}{Medical University of Innsbruck, Innsbruck, Austria}

  \icmlaffiliation{aumc}{Amsterdam UMC, Vrije Universiteit Amsterdam, Amsterdam, The Netherlands}

  \icmlcorrespondingauthor{Patrick Tirler}{patrick.tirler@i-med.ac.at}

  \icmlkeywords{Electronic health records, generative models, temporal point processes, normalizing flows, foundation models}

  \vskip 0.3in
]

\printAffiliationsAndNotice{}

\begin{abstract}
Autoregressive models of electronic health records (EHRs) often represent event codes, times, and numerical measurements as separate discrete tokens, increasing sequence length and losing information through discretization. We introduce \ethosflex{}, which reads and generates event times and numerical measurements as continuous values in their original units and fuses the code, time, and value of each event into a single sequence position. On MIMIC-IV, \ethosflex{} improves over ETHOS across zero-shot outcome prediction and laboratory tasks while requiring approximately two-fifths of the inference compute. Controlled experiments show that continuous value outputs improve laboratory prediction and the fused event representation benefits outcome prediction, whereas continuous time has only small effects relative to discrete intervals.
\end{abstract}

\section{Introduction}

Electronic health records (EHRs) document a patient's clinical history as a sequence of timestamped events, each with a clinical code and an optional numerical value \citep{mcdermott2026meds}. Autoregressive generative models such as ETHOS \citep{renc2024ethos,renc2025ares}, CEHR-XGPT \citep{pang2025cehrxgpt}, and Delphi-2M \citep{shmatko2025delphi} learn to generate such sequences. By sampling future patient trajectories, these autoregressive models can estimate clinical outcome risks without task-specific training (``zero-shot''). Doing so requires them to both read past events and generate future ones.

Representing code, time, and value as separate discrete tokens, as in ETHOS \citep{renc2024ethos,renc2025ares}, makes EHRs compatible with standard language models. However, it loses temporal and numerical detail. Concurrent work by \citet{mccann2026continuous} investigates the role of continuous-value tokenization in zero-shot prediction, reporting improvements in next-value prediction but clinical performance comparable to discrete tokens. It therefore remains open where continuous time and values benefit zero-shot prediction and how they should be read and generated.

\begin{figure*}[t]
  \centering
  \resizebox{\textwidth}{!}{\input{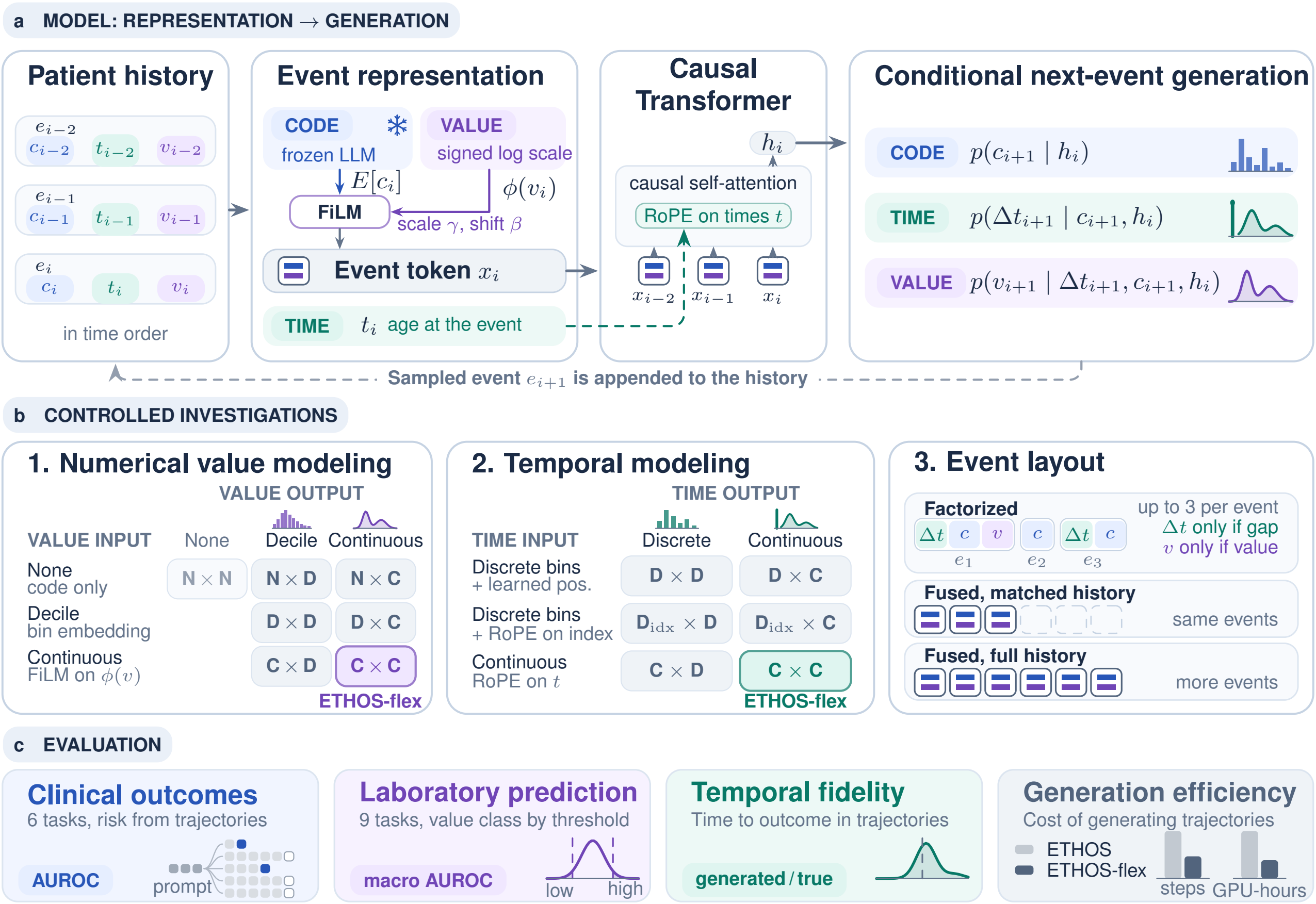}}
  \caption{Overview of \ethosflex{} and its experimental evaluation. a: \ethosflex{} represents each clinical event using a single sequence position, incorporates continuous temporal information through RoPE and numerical measurements through FiLM, and autoregressively generates event codes, inter-event times, and numerical values. b: Three controlled investigations disentangle the effects of numerical value input and output representations, temporal input and output representations, and event layout. c: Evaluation on MIMIC-IV and its emergency department module covers zero-shot clinical outcome prediction, laboratory prediction, temporal fidelity, and generation efficiency.}
  \label{fig:ethos-flex-overview}
\end{figure*}

We introduce \ethosflex{}, an autoregressive model that reads and generates event times and numerical measurements as continuous quantities (Figure~\ref{fig:ethos-flex-overview}a). On the input side, clinical codes are embedded from their textual descriptions using a frozen language model, numerical measurements modulate these embeddings through feature-wise linear modulation (FiLM) \citep{perez2018film}, and continuous event times enter through rotary position embeddings (RoPE) \citep{su2024roformer}. On the output side, the model generates an event code, followed by its time gap conditioned on the code and its numerical measurement conditioned on both. Rather than discretizing time and values, it models positive time gaps and numerical measurements with conditional rational-quadratic spline flows, following \citet{draxler2025flextpp}, while explicitly accounting for simultaneous events and events without measurements. \ethosflex{} also represents each event at a single sequence position \citep{lee2026representation,guo2026tokenization}, which we refer to as the fused layout.

We investigate the contributions of these design choices in controlled experiments (Figure~\ref{fig:ethos-flex-overview}b). First, we independently vary the input representation and output distribution of numerical measurements and time, isolating where continuous modeling provides benefits. Second, we compare fused to factorized event layouts while holding the amount of history constant, separating the effect of event representation from the additional context accommodated by shorter sequences. We evaluate on MIMIC-IV and its emergency department (ED) module \citep{johnson2023mimiciv,johnson2023mimicived}, covering zero-shot clinical outcome tasks, laboratory forecasting, laboratory result anticipation, and the timing of generated outcomes (Figure~\ref{fig:ethos-flex-overview}c). We compare \ethosflex{} against our reproduction of ETHOS. Our main findings are:

\begin{itemize}
  \item \ethosflex{} outperforms ETHOS on zero-shot outcome prediction and laboratory tasks while requiring approximately two-fifths of the inference compute.
  \item Continuous \textit{values} improve laboratory prediction, whereas they offer little advantage over deciles for clinical outcomes.
  \item Continuous \textit{time} provides only modest benefits over discrete intervals for both outcome prediction and the timing of generated outcomes.
  \item A \textit{fused} event layout improves outcome prediction even when history is held constant, particularly when time and values are modeled continuously.
\end{itemize}

Continuous modeling is thus competitive across tasks and matters most when the prediction target depends on information that discretization discards.

\section{Related Work}\label{sec:related}

\paragraph{Generative EHR models.}
Autoregressive models of EHRs predict future clinical events from longitudinal patient records. Early work used next-event objectives to learn representations for supervised tasks \citep{steinberg2021clmbr} or to forecast future visits and clinical concepts \citep{yang2023transformehr,kraljevic2024foresight}. More recent models sample complete future trajectories, enabling long-term disease forecasting \citep{shmatko2025delphi} and zero-shot risk estimation \citep{renc2024ethos,renc2025ares,pang2025cehrxgpt}, where large-scale models can match or exceed task-specific supervised baselines \citep{waxler2025generative}. Across these models, how values and time are represented and generated shapes both predictive performance and the cost of trajectory sampling.

\paragraph{Numerical value modeling.}
How numerical measurements are read and generated varies widely across EHR models. On the input side, LabTOP \citep{im2025labtop} shows that digit-wise value tokens outperform quantiles for laboratory prediction. \citet{montgomery2026numeric} compare discrete, continuous, and FiLM-based value encodings and find that FiLM helps on precision-sensitive synthetic tasks, with modest, task-dependent clinical gains. PORTER \citep{guo2026porter} pairs FiLM-modulated numerical inputs with frozen text embeddings of clinical codes, which also improve supervised prediction over learned code embeddings \citep{alattrach2025rethinking}. On the output side, continuous-value EHR models typically predict Gaussian measurements, either independently \citep{mcdermott2023esgpt,gadd2026survivehr} or conditional on time \citep{mcdermott2023esgpt,loza2025multivariategpt,mccann2026continuous}. \ethosflex{} adopts the text-embedded codes and FiLM-modulated value inputs of PORTER \citep{guo2026porter} and, following FlexTPP \citep{draxler2025flextpp}, models continuous measurements in their original units using spline flows conditioned on both the code and inter-event time.

\paragraph{Temporal modeling.}
Event times enter EHR models through discrete interval tokens \citep{renc2024ethos,renc2025ares},  additive continuous time or age embeddings \citep{pang2021cehrbert,fallahpour2024ehrmamba,shmatko2025delphi,gadd2026survivehr}, or rotary position embeddings (RoPE) over event times \citep{steinberg2024motor,kang2026timeconditioned}. Beyond discrete intervals, future inter-event times have been modeled using exponential or hazard-based formulations \citep{steinberg2024motor,shmatko2025delphi,gadd2026survivehr}, Gaussian distributions \citep{loza2025multivariategpt,mccann2026continuous}, log-normal mixtures \citep{shchur2019intensity,mcdermott2023esgpt}, or normalizing flows \citep{shchur2019intensity,draxler2025flextpp}. Waiting times are often predicted independently of the next code \citep{shchur2019intensity,shmatko2025delphi} or before the code is sampled \citep{draxler2025flextpp,loza2025multivariategpt,kang2026timeconditioned}. \ethosflex{} uses RoPE over event times on the input side, predicts the code first, and models inter-event times with code-conditioned spline flows and an explicit point mass for simultaneous events.

\paragraph{Event layout.}
Token-based EHR models such as ETHOS \citep{renc2024ethos,renc2025ares} place an event's code, time, and numerical value at separate sequence positions. Controlled tokenization studies using linear probes on frozen representations show that fusing codes with their values and encoding time positionally outperform separate value and time tokens \citep{lee2026representation,guo2026tokenization}. \citet{guo2026tokenization} further show that the benefits of code--value fusion persist when matching event history at inference. In autoregressive EHR models, \citet{mccann2026continuous} compare discrete, separate continuous, and fused continuous value representations, finding that fusion shortens sequences while clinical performance remains comparable to discrete tokens. \ethosflex{} represents each event at a single sequence position, and we extend these comparisons to autoregressive trajectory generation under matched event history for both discrete and continuous representations of time and values.

\section{\ethosflex{}}\label{sec:ethos-flex}

\ethosflex{} models a patient record as a sequence of clinical events and predicts each subsequent event autoregressively. It models event times and numerical measurements continuously---both in its input representations and in its conditional output
distributions---and represents each event at a single sequence
position (Figure~\ref{fig:ethos-flex-overview}). We first define the event sequence, then describe its input representation and the conditional distributions used to generate the next event, and finally the trajectory-generation procedure. Implementation details of every component are given in Appendix~\ref{app:method-details}.

\subsection{Problem formulation}\label{sec:formulation}

We describe the record of a single patient and omit the patient index. Let $s$ denote the patient's static context, such as demographic information, and let the longitudinal record be a sequence of events $e_{1:n}=(e_1,\dots,e_n)$ of patient-specific length $n$, where $e_i=(c_i,t_i,v_i)$. Here, $c_i\in\mathcal{C}$ is a clinical code from a vocabulary $\mathcal{C}$, $t_i\in\mathbb{R}_{\geq 0}$ is the event time in days since birth, and $v_i\in\mathbb{R}\cup\{\no\}$ is an associated numerical measurement, with $v_i=\no$ if the event carries no value. Events are ordered in time, $t_1\leq\dots\leq t_n$. We define the inter-event time as $\Delta t_i=t_i-t_{i-1}\geq 0$, which permits multiple events to occur at the same timestamp.

Given the static context and the history $e_{\leq i}$, a causal Transformer produces a hidden state
$h_i=\operatorname{Transformer}(s,e_{\leq i})\in\mathbb{R}^d$ of model width $d$, which parameterizes the next-event distribution as
\begin{equation}
\begin{split}
  p(e_{i+1}\mid s,e_{\leq i})
  ={}&p(c_{i+1}\mid h_i)\,
   p(\Delta t_{i+1}\mid c_{i+1},h_i)\\
  &\times p(v_{i+1}\mid \Delta t_{i+1},c_{i+1},h_i).
\end{split}
  \label{eq:event-factorization}
\end{equation}
In the next section, we describe how the observed event history is encoded to produce the hidden state $h_i$.

\subsection{Event representation}\label{sec:representation}

\paragraph{Fused event layout.}
In \ethosflex{}, each event $e_i$ is represented by a single input vector $x_i\in\mathbb{R}^d$ and therefore occupies one Transformer sequence position. Its code and, when present, its numerical value are combined into $x_i$, while its time $t_i$ enters separately through the attention mechanism. We refer to this as the \emph{fused} event layout \citep{lee2026representation, guo2026tokenization}. The resulting sequence, together with the patient's static context, is processed by a causal Transformer. Its output at position $i$ is the hidden state $h_i$.

\paragraph{Codes and numerical values.}
Each clinical code is embedded from its textual description using a frozen text encoder followed by a learned projection, yielding an embedding $E[c_i]\in\mathbb{R}^d$. Numerical measurements are represented by a fixed periodic encoding of their log-magnitude, together with their sign and an indicator for zero, denoted by $\phi(v_i)$. When an event has a value, a small network maps the code embedding and value encoding to feature-wise scale and shift parameters, which modulate the code embedding through the feature-wise linear modulation (FiLM) of \citet{perez2018film}. The resulting vector $x_i$ is the input representation of the event. For events without a numerical measurement, the code embedding is used without value modulation. Importantly, the encoding is applied to the raw measurement in its original unit, without per-code normalization or cohort-specific value quantiles.

\paragraph{Continuous temporal representation.}
We incorporate time through the rotary position embeddings (RoPE) of \citet{su2024roformer}, applied to the attention queries and keys using the event's absolute age $t_i$ rather than its index in the sequence. Consequently, the attention score between two events depends on the elapsed time $t_i-t_j$, not on how many events lie between them.

\subsection{Conditional event generation}\label{sec:output}

Given the hidden state $h_i$, the output heads parameterize the three conditional distributions in Equation~\ref{eq:event-factorization}.

\paragraph{Event code.}
The next clinical code is modeled by a categorical distribution over the code vocabulary. The weights of the output classifier are tied to the input code embeddings \citep{press2017using}, so that the textual code representations are used both to encode observed events and to score candidate future events.

\paragraph{Inter-event time.}
The time head predicts a mixture of a point mass at zero and a continuous density over positive gaps:
\begin{equation}
\begin{split}
  p(\Delta t\mid c,h)
  ={}&\pi(c,h)\,\delta_0(\Delta t)\\
   &+[1-\pi(c,h)]\,f(\Delta t\mid c,h),
\end{split}
  \label{eq:time-mixture}
\end{equation}
where $\pi(c,h)\in[0,1]$ is the predicted probability that the event occurs at the same time as the preceding one, and $\delta_0$ denotes a point mass at $\Delta t=0$. The positive-gap density $f$ is parameterized by a rational-quadratic spline flow over the log gap $\ln\Delta t$, following FlexTPP \citep{draxler2025flextpp}.

\paragraph{Numerical measurement.}
Not every clinical event carries a numerical measurement. The value head therefore first predicts whether a value is present and, conditional on its presence, models the measurement with a continuous density:
\begin{equation}
\begin{split}
  p(v\mid \Delta t,c,h)
  ={}&[1-\rho(\Delta t,c,h)]\,\delta_{\no}(v)\\
   &+\rho(\Delta t,c,h)\,q(v\mid \Delta t,c,h),
\end{split}
  \label{eq:value-mixture}
\end{equation}
where $\rho(\Delta t,c,h)\in[0,1]$ is the predicted probability that the event carries a value, and $\delta_{\no}$ is a point mass for events without a value. As with the time density, we parameterize $q$ using a rational-quadratic spline flow, here applied to a signed log transformation of the measurement.

\paragraph{Training objective.}
We train the model by minimizing the negative log-likelihood of the next event under Equation~\ref{eq:event-factorization}, which decomposes into the sum of the negative log-likelihoods of the code, inter-event time, and numerical measurement.

\subsection{Autoregressive trajectory generation}\label{sec:generation}

Because every factor of Equation~\ref{eq:event-factorization} is an explicit distribution, \ethosflex{} generates future trajectories at inference time by repeatedly sampling the next event: its code from the categorical distribution, its inter-event time from Equation~\ref{eq:time-mixture}, and its value from Equation~\ref{eq:value-mixture}, advancing the clock as $t_{i+1}=t_i+\Delta t_{i+1}$. Each sampled event is appended to the history until a stopping event or time horizon is reached, and the probability of any future event, or the distribution of its time or value, is estimated by Monte Carlo over many trajectories.

\section{Experiments}\label{sec:experiments}

\subsection{Data and evaluation tasks}

We use MIMIC-IV and its ED module \citep{johnson2023mimiciv,johnson2023mimicived}. Its 299,712 patients are split at random into 90\% for training and 10\% for testing; the value deciles and the validation set come from the training patients only, and every task is evaluated on all of its samples among the test patients. Further details on cohort construction, data splits, and task definitions are given in Appendix~\ref{app:data}. All tasks are evaluated zero-shot, without task-specific training. Every task presents a model with a \emph{prompt}, a test patient's record up to a prediction time, and asks about the events that follow.

\paragraph{Clinical outcomes.} Following \citet{renc2024ethos,renc2025ares}, six tasks predict binary clinical outcomes: ED hospitalization and ED critical outcome at the end of ED triage, hospital mortality and ICU admission or death at admission to hospital, ICU mortality at ICU admission, and readmission or death at discharge from hospital. The predicted probability is the share of 100 generated trajectories in which the outcome occurs, and we report its AUROC.

\paragraph{Lab forecasting.} Following \citet{hur2024genhpf}, four tasks predict whether the mean measurement of creatinine, bilirubin, platelets, or white blood cells 24--36 hours after ICU admission falls within clinically defined value ranges, given the patient history up to 12 hours after admission. The probability of each range is estimated as the proportion of trajectories whose mean falls within that range, among those generating at least one measurement in the target window. We report macro one-vs-rest AUROC.

\paragraph{Lab result anticipation.} Following \citet{wornow2023ehrshot}, five tasks predict thrombocytopenia, hyperkalemia, hypoglycemia, hyponatremia, or anemia immediately before the result is recorded. Since the code and time of the next event are known, the probabilities of each range are read directly from its predicted value distribution rather than from generated trajectories. We report macro one-vs-rest AUROC.

\subsection{Models and training}\label{sec:models}

\paragraph{Baselines.} ETHOS \citep{renc2024ethos,renc2025ares} represents patient records as sequences of discrete tokens, with one or more tokens per clinical code, decile tokens for numerical values, and interval tokens for time gaps of at least five minutes. We call this the \emph{factorized} layout and refer to the interval and decile classes as \emph{discrete} time and values, in contrast to the continuous representations of \ethosflex{}. We compare \ethosflex{} with our reproduction of ETHOS and with \ethost{}, a variant that differs from ETHOS only in writing each code as a single token with the text embedding of \ethosflex{} (Appendix~\ref{app:reproduction}).

\paragraph{Architecture and training.} Unless stated otherwise, every model is a six-layer Transformer with eight heads, width $d=512$, and a context of 2,048 positions. More details on the training setup are given in Appendix~\ref{app:training-details}. Beyond the controlled experiments below, Appendix~\ref{app:design-choices} replaces individual components of \ethosflex{} with alternatives from prior work. The code used in this work builds on the ETHOS codebase \citep{renc2025ares} and will be released at \url{https://github.com/rockenschaub-lab/ethos-flex}.

\subsection{Main comparison}\label{sec:main}

We compare \ethosflex{} with ETHOS and \ethost{}. Since our primary interest is the difference in performance between models, we use a paired patient-level Poisson bootstrap with 1,000 resamples. Each resample draws a different set of patients, on which both models are evaluated, and the difference in their AUROCs is computed. We report the difference between the point estimates, $\Delta$, together with its 95\% percentile interval across bootstrap resamples. Since each model is trained only once, these intervals reflect uncertainty due to the choice of test patients, but not variation across training runs. Further details of the bootstrap procedure are provided in Appendix~\ref{app:data}.

Figure~\ref{fig:main-results} shows the differences from ETHOS for each task. Appendix~\ref{app:main} provides the complete task-level results and calibration analyses.

Table~\ref{tab:compute} reports model size and inference compute. We report inference compute as GPU-hours for the whole test set rather than as time per patient, since our inference code is optimized for generating trajectories for many patients at once rather than for a single patient. Appendix~\ref{app:inference-efficiency} describes these optimizations, such as key--value caching, prefix sharing, and batching across patients.

\begin{figure*}[t]
\centering
\includegraphics{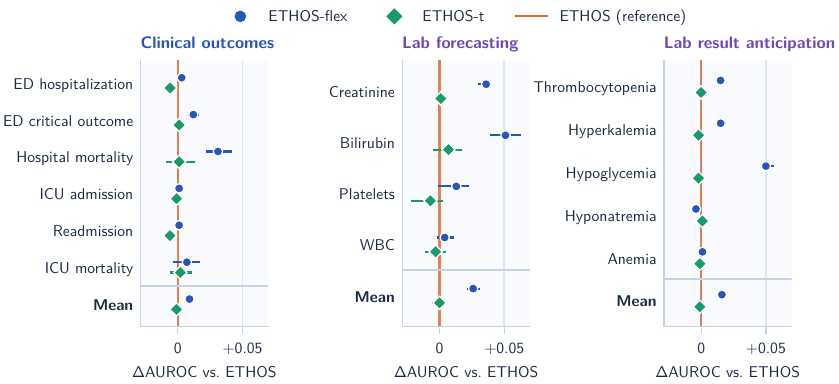}
\caption{Main comparison relative to ETHOS: the paired difference in AUROC of \ethosflex{} and \ethost{} from ETHOS (the line at zero), for the clinical outcomes and the macro AUROC of the laboratory tasks, with the 95\% interval of the difference over the same bootstrap resamples of the test patients; the last row of each panel is the mean over the task set.}
\label{fig:main-results}
\end{figure*}

\begin{table}[t]
\centering
\footnotesize
\setlength{\tabcolsep}{4pt}
\begin{tabular}{lcccc}
\toprule
& \multicolumn{2}{c}{Parameters} & \multicolumn{2}{c}{Inference} \\
\cmidrule(lr){2-3}\cmidrule(lr){4-5}
Model & Trainable & Frozen & Steps/traj. & GPU-h \\
\midrule
ETHOS & 22.2M & -- & 200.6 & 43.4 \\
\ethost{} & 21.2M & 84.1M & 156.4 & 39.4 \\
\ethosflex{} & 24.5M & 84.0M & 94.7 & 17.0 \\
\bottomrule
\end{tabular}
\caption{Model size and inference compute: trainable and frozen parameters, generation steps per trajectory, and H200 GPU-hours for the six outcome tasks on the whole test set. Frozen parameters are the precomputed vocabulary embeddings, not the text encoder itself.}
\label{tab:compute}
\end{table}

\paragraph{Results.} \ethosflex{} outperforms ETHOS on all three task sets: by 0.009 [.007, .012] AUROC on clinical outcomes, 0.026 [.021, .031] on lab forecasting and 0.016 [.014, .017] on lab result anticipation. \ethost{}, which differs from ETHOS only in its text-embedded codes, performs on par with ETHOS on all three. The gain therefore comes from how \ethosflex{} represents events, times, and values, which the following experiments examine. \ethosflex{} is also better calibrated than ETHOS on all three task sets (Appendix~\ref{app:calibration}), and needs half the generation steps of ETHOS and two-fifths of its inference GPU-hours.

\subsection{What do continuous values contribute?}\label{sec:value-experiment}

\begin{figure*}[!t]
\centering
\includegraphics[width=\textwidth]{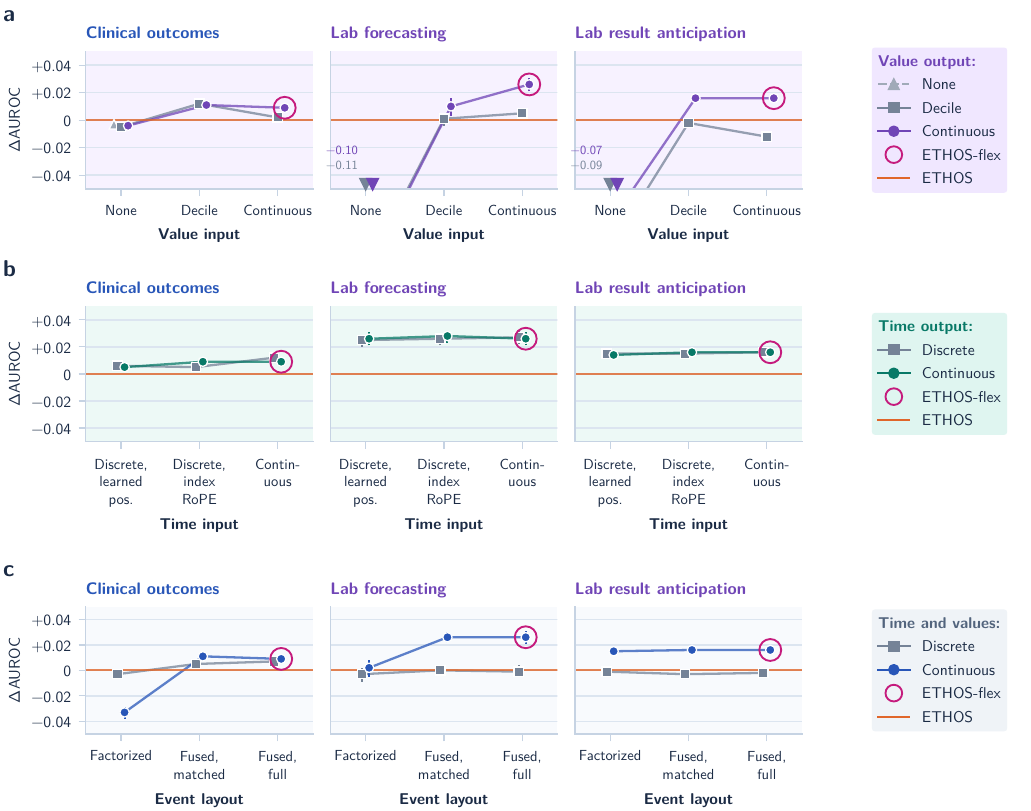}
\caption{Controlled experiments: paired difference from ETHOS (orange line) in mean AUROC per task set; the ringed point is \ethosflex{}. (a) Against the value input, one line per value output; the variant without values cannot answer the laboratory tasks. (b) Against the time input, one line per time output. (c) Against the event layout, one line per representation of time and values. Arrows mark differences below the shared range of $\pm 0.05$. Error bars are 95\% patient-level bootstrap intervals.}
\label{fig:controlled}
\end{figure*}

To isolate the effects of value modeling, we independently vary the representation of values at the input and output, while retaining continuous time and the fused event layout. The input is either the continuous encoding of Section~\ref{sec:representation}, the value's decile among the training values of its code, or absent, in which case the model reads only the code. The output is either the continuous density of Equation~\ref{eq:value-mixture} or a categorical distribution over deciles (Appendix~\ref{app:discrete-details}). We also include a variant that neither reads nor predicts values, which serves as a reference for the outcome tasks. Figure~\ref{fig:controlled}a shows the paired differences from ETHOS for all seven variants.

\paragraph{Results.} The contribution of value modeling differs between outcome and laboratory prediction. For outcome prediction, providing values improves mean AUROC by 0.012 [.009, .015] over omitting them, but their representation matters little: decile inputs and outputs perform comparably to continuous ones. The laboratory tasks, in contrast, benefit clearly from value inputs (AUROC gains of 0.081–0.128). Relative to ETHOS, however, they improve only with continuous value outputs, by 0.010–0.016 with decile inputs and 0.016–0.026 with continuous inputs.

\subsection{What does continuous time contribute?}\label{sec:time-experiment}

Analogously, to isolate the effects of temporal modeling, we independently vary the time input representation and output distribution, while retaining continuous numerical values and the fused event layout. The time input is either continuous, using RoPE over event times (Section~\ref{sec:representation}), or discrete, using one of the 19 ETHOS intervals or a ``no gap'' class for intervals shorter than five minutes. In the discrete case, a learned embedding of the interval class is added to the event's code embedding. The time output is either the continuous gap distribution of Equation~\ref{eq:time-mixture} or a categorical distribution over the same 20 discrete interval classes (Appendix~\ref{app:discrete-details}).

The discrete input requires an additional representation of event order. In ETHOS, this is provided by learned positional embeddings of the event index, which differ from the continuous input in more than just the representation of time. To isolate these effects, we also evaluate the discrete input with RoPE over the event index. This variant differs from the continuous input only in using the event index rather than the event time as the RoPE coordinate. Figure~\ref{fig:controlled}b shows the paired differences from ETHOS for all six variants.

\paragraph{Results.} The representation of time has only a small effect on AUROC. Using RoPE over event times rather than event indices improves mean outcome AUROC by 0.007 [.005, .009] with a discrete time output, but not measurably with the continuous output of \ethosflex{} (0.000 [$-$.001, .003]). Replacing learned positional embeddings with RoPE over event indices has no measurable effect with a discrete time output and a small one with a continuous output (0.004 [.002, .006]). The output distribution matters little as well: all six variants lie between 0.005 and 0.012 above ETHOS. Performance on lab forecasting and lab result anticipation is similar across all variants.

\paragraph{Temporal fidelity.} AUROC measures whether generated trajectories reach an outcome, but not when. We therefore score the $\log_{10}$ times at which trajectories reach the outcome against the true time using the fair continuous ranked probability score (CRPS) \citep{gneiting2007crps,ferro2014fair}, which generalizes absolute error to probabilistic forecasts. We use the positive samples that every compared model reaches in at least two trajectories (Appendix~\ref{app:crps}).

\ethosflex{} achieves the lowest mean CRPS across tasks, 0.004 $[-.008, .000]$ below ETHOS (Figure~\ref{fig:time-crps} in Appendix~\ref{app:controlled}), although the 95\% interval of the difference includes zero. 
The improvement is clearest for ED hospitalization, ED critical outcome, and ICU admission, while differences for hospital mortality, readmission, and ICU mortality remain inconclusive. Figure~\ref{fig:time-to-event} in Appendix~\ref{app:time-to-event} provides a task-level comparison of the generated outcome time distributions.

\subsection{Isolating the effect of the fused layout}\label{sec:layout-experiment}

The fused layout represents each clinical event at a single sequence position, combining its code and numerical value, whereas the factorized layout represents an event's attributes at separate positions. This changes both how event attributes are represented and how much history fits within a fixed context length. To disentangle these effects, we compare three layouts: factorized, fused with a history matched to the factorized layout, and fused with the full history that fits into the context. We perform this comparison with both discrete and continuous representations of time and values. Figure~\ref{fig:controlled}c shows the paired differences from ETHOS for all six variants.

\paragraph{Results.} The benefit of the fused layout comes primarily from combining an event's attributes at a single position, rather than from accommodating more history. With discrete time and values, history-matched fusion improves mean outcome AUROC by 0.008 [.005, .010]; with continuous time and values, the improvement is 0.044 [.040, .048]. In the latter case, the factorized layout falls 0.033 [.029, .038] below ETHOS, while the history-matched fused layout is 0.011 [.008, .013] above it, indicating that continuous representations benefit from fusion. Using the full history changes AUROC by at most 0.002. On lab forecasting, fusion helps only with continuous time and values (0.024 [.019, .030]), while all layouts perform similarly on lab result anticipation.

\subsection{Comparing individual design choices}
To test whether \ethosflex{}'s performance depends on how continuous time and values are parameterized, we replace individual components one at a time with alternatives from prior work---covering time and value inputs, output densities, and output ordering (Appendix~\ref{app:design-choices}). To limit compute, these 12 comparisons use width 256 and up to 100,000 training steps. Differences from the \ethosflex{} reference are tested with Holm-corrected significance tests using patient-level bootstrap (Table~\ref{tab:design-choices}).

\paragraph{Results.}
No alternative improves significantly on \ethosflex{} on any metric, and none changes lab forecasting AUROC significantly. On the input side, adding sinusoidal age embeddings instead of RoPE \citep{shmatko2025delphi,gadd2026survivehr} or scaling code embeddings by standardized values \citep{mcdermott2023esgpt} reduces outcome AUROC by 0.014 and 0.013 while worsening outcome-time CRPS by 0.016 and 0.006; additive value projections perform closer to FiLM but require per-code training statistics. On the output side, omitting the point mass for simultaneous events \citep{draxler2025flextpp} lowers outcome AUROC by 0.011 and worsens CRPS by 0.015, and replacing the value spline with a Gaussian \citep{gadd2026survivehr,loza2025multivariategpt,mcdermott2023esgpt} lowers outcome and lab anticipation AUROC by 0.009 and 0.008. Finally, replacing the time spline with a log-normal mixture, decoupling waiting times from the next code, using competing exponentials, or predicting gaps before codes leaves AUROC essentially unchanged but degrades outcome-time CRPS by 0.009--0.034.

\section{Discussion}\label{sec:discussion}

A generative model must both read past events and produce future ones. Prior work has mostly assessed continuous time and values in the input or compared full architectures in which layout, inputs, and output distributions change together. By varying each component independently, our experiments isolate where and how continuous modeling benefits zero-shot clinical prediction. 

\paragraph{Values.}
Our results suggest that including numerical values is more important for clinical outcome prediction than the precision with which they are represented. This is consistent with the limited benefits of continuous over discrete value inputs reported by \citet{lee2026representation} and the comparable clinical performance of continuous and discrete tokenization in \citet{mccann2026continuous}. For laboratory prediction, however, clinical thresholds need not align with the boundaries of the training-set deciles. A model that predicts deciles can adjust the probability of each decile based on the patient history, but not the distribution of values within it. Continuous output distributions remove this restriction, allowing the model to estimate probabilities for arbitrary clinical thresholds, and drive the main gains on both laboratory task sets. Continuous inputs provide further benefit on lab forecasting, whereas continuous outputs alone suffice for single-step lab result anticipation. Finer discretizations such as the digit-wise tokens of \citet{im2025labtop} address the same resolution limit and may narrow this gap. Within continuous models, the choice of parameterization also matters: replacing the spline flow with a Gaussian value head \citep{gadd2026survivehr,loza2025multivariategpt} lowers both outcome and lab result anticipation AUROC, whereas reading raw measurements via FiLM matches or outperforms standardized value inputs without requiring per-code normalization statistics or training-set quantiles.

\paragraph{Time.} In contrast to laboratory values, the benefits of modeling time continuously are modest. While task AUROCs change little across time representations, continuous time inputs and outputs each slightly improve the timing of generated outcomes when introduced separately, although their benefits are not additive. The logarithmic spacing of time intervals in ETHOS already preserves finer temporal resolution for short gaps and coarser resolution for longer gaps, which appears sufficient for predicting clinical outcomes over hours to days. Continuous time outputs nevertheless remove the need to specify the resolution and boundaries of a discretization grid in advance and may be more beneficial for tasks requiring precise event timing. Again, the choice of parameterization matters: replacing RoPE with additive age embeddings or omitting the point mass for simultaneous events substantially degrades both outcome AUROC and CRPS.

\paragraph{Event layout.}
Fusing each event into a single sequence position improves prediction through the event representation itself rather than by fitting more history into the context window. By matching event history during both training and inference, we extend the linear-probe findings of \citet{lee2026representation} and \citet{guo2026tokenization} to autoregressive generation. Fusion is particularly consequential when time and values are continuous: in the factorized layout, continuous representations fall below ETHOS on clinical outcomes and lose their advantage on lab forecasting, while fusing attributes recovers both. Beyond predictive performance, the fused event layout reduces inference compute to less than half that of \ethost{} and roughly two-fifths that of ETHOS, substantially lowering the cost of Monte Carlo trajectory sampling.

\paragraph{Limitations.} Our evaluation is limited to a single hospital dataset (MIMIC-IV) and focuses primarily on acute-stay tasks. Each model is trained once, so our bootstrap intervals capture test-patient sampling rather than variation across training runs. Small differences in AUROC, particularly in the time experiment and architectural comparisons, should therefore be interpreted with caution. Our discrete value baseline uses the
deciles of ETHOS, leaving open whether the benefits of continuous
modeling persist against finer or digit-wise tokenizations. Finally, all models are relatively small.
While prior work reports diminishing returns from scaling on
MIMIC-IV \citep{zhang2025exploring}, larger datasets may continue
to benefit from increased model size \citep{waxler2025generative}.
Whether our findings extend to larger models and datasets remains open.

\section{Conclusion}

We introduced \ethosflex{}, an autoregressive EHR model that reads and generates event times and numerical measurements as continuous values in their original units and represents each event at a single sequence position. On MIMIC-IV, \ethosflex{} improves zero-shot clinical prediction over ETHOS across clinical outcome and laboratory tasks at roughly two-fifths of the inference compute. More broadly, our experiments show that continuous modeling matters primarily when discretization discards target-relevant information and depends closely on parameterization, whereas a fused event layout delivers broader predictive and computational gains.

\section*{Acknowledgements}

This work was supported by the European Research Council
(ERC) under the European Union's Horizon Europe programme
(GPT-MEDIC, Grant Agreement No. 101220027).

Funded by the European Union. Views and opinions expressed
are however those of the author(s) only and do not
necessarily reflect those of the European Union or the
European Research Council Executive Agency. Neither the
European Union nor the granting authority can be held
responsible for them.

\section*{Impact Statement}

This work studies generative models of electronic health records, which may eventually support clinical risk prediction and forecasting. The models presented here are research artifacts trained on de-identified records from a single hospital under the data use agreement of MIMIC-IV. They have not been validated for clinical use, and their predictions may reflect the practice patterns and biases of that hospital and its patient population. Models that generate patient trajectories may also reproduce parts of their training records, so their release and the release of generated data require the same care as the underlying records.

\section*{AI Disclosure Statement}
We used generative AI tools (LLM-based coding and language assistants) to assist with implementing and debugging experimental code, creating figures, drafting portions of the manuscript, and reviewing the manuscript for clarity, consistency, and potential errors. All AI-assisted code and figure scripts were reviewed, tested, and modified as necessary by the authors, who verified the correctness of the final implementation and experimental results. All drafted text and review suggestions were critically evaluated and edited by the authors, who independently checked the scientific claims, reported numbers, and cited references. The authors take full responsibility for the content of this paper.


\bibliography{references}

@inproceedings{wornow2023ehrshot,
 author = {Wornow, Michael and Thapa, Rahul and Steinberg, Ethan and Fries, Jason and Shah, Nigam},
 booktitle = {Advances in Neural Information Processing Systems},
 doi = {10.52202/075280-2933},
 pages = {67125--67137},
 publisher = {Curran Associates, Inc.},
 title = {{EHRSHOT}: An {EHR} Benchmark for Few-Shot Evaluation of Foundation Models},
 volume = {36},
 year = {2023}
}

@article{hur2024genhpf,
  author={Hur, Kyunghoon and Oh, Jungwoo and Kim, Junu and Kim, Jiyoun and Lee, Min Jae and Cho, Eunbyeol and Moon, Seong-Eun and Kim, Young-Hak and Atallah, Louis and Choi, Edward},
  journal={IEEE Journal of Biomedical and Health Informatics}, 
  title={{GenHPF}: General Healthcare Predictive Framework for Multi-Task Multi-Source Learning}, 
  year={2024},
  volume={28},
  number={1},
  pages={502-513},
  doi={10.1109/JBHI.2023.3327951}
}

@article{renc2024ethos,
  title={Zero shot health trajectory prediction using transformer},
  author={Renc, Pawel and Jia, Yugang and Samir, Anthony E and Was, Jaroslaw and Li, Quanzheng and Bates, David W and Sitek, Arkadiusz},
  journal={NPJ digital medicine},
  volume={7},
  number={1},
  pages={256},
  year={2024},
  publisher={Nature Publishing Group UK, London},
  doi     = {10.1038/s41746-024-01235-0}
}

@article{renc2025ares,
  title={Foundation model of electronic medical records for adaptive risk estimation},
  author={Renc, Pawel and Grzeszczyk, Michal K and Oufattole, Nassim and Goode, Deirdre and Jia, Yugang and Bieganski, Szymon and McDermott, Matthew BA and Was, Jaroslaw and Samir, Anthony E and Cunningham, Jonathan W and others},
  journal={GigaScience},
  volume={14},
  pages={giaf107},
  year={2025},
  publisher={Oxford University Press}
}

@article{solo2026scope,
  title={Efficient Generative Prediction for {EHR} Foundation Models: The {SCOPE} and {REACH} Estimators},
  author={Solo, Luke and McDermott, Matthew and Parker, William F and Ramadan, Bashar and Burkhart, Michael C and Beaulieu-Jones, Brett K},
  journal={arXiv preprint arXiv:2602.03730},
  year={2026}
}

@inproceedings{draxler2025flextpp,
 author = {Draxler, Felix and Meng, Yang and Nelson, Kai and Laskowski, Lukas and Yang, Yibo and Karaletsos, Theofanis and Mandt, Stephan},
 booktitle = {Advances in Neural Information Processing Systems},
 doi = {10.52202/085713-3833},
 pages = {114948--114980},
 publisher = {Curran Associates, Inc.},
 title = {Transformers for Mixed-type Event Sequences},
 volume = {38, Main Conference},
 year = {2025}
}

@article{mcdermott2026meds,
author = {Matthew B. A. McDermott  and Ethan Steinberg  and Jason A. Fries  and Robin P. van de Water  and Chao Pang  and Patrick Rockenschaub  and Pawel Renc  and Jungwoo Oh  and Kamilė Stankevičiūtė  and Justin Xu  and Tom J. Pollard  and Nassim Oufattole  and Michael Wornow  and Teya S. Bergamaschi  and Hyewon Jeong  and Simon A. Lee  and Vincent Jeanselme  and Kiril V. Klein  and Mikkel Odgaard  and Maria E. Montgomery  and Arkadiusz Sitek  and Mads Nielsen  and Jeffrey N. Chiang  and Noa Dagan  and Isaac Kohane  and Shalmali Joshi  and Edward Choi  and Nigam H. Shah },
title = {{MEDS} --- An Emerging Data Standard and Ecosystem for Health {AI} Research},
journal = {NEJM AI},
volume = {3},
number = {6},
pages = {AIra2501253},
year = {2026},
doi = {10.1056/AIra2501253},
}

@article{johnson2023mimiciv,
  title={{MIMIC-IV}, a freely accessible electronic health record dataset},
  author={Johnson, Alistair EW and Bulgarelli, Lucas and Shen, Lu and Gayles, Alvin and Shammout, Ayad and Horng, Steven and Pollard, Tom J and Hao, Sicheng and Moody, Benjamin and Gow, Brian and others},
  journal={Scientific data},
  volume={10},
  number={1},
  pages={1},
  year={2023},
  publisher={Nature Publishing Group UK, London}
}

@inproceedings{shchur2019intensity,
  author={Shchur, Oleksandr and Bilo{\v{s}}, Marin and G{\"u}nnemann, Stephan},
  title={Intensity-Free Learning of Temporal Point Processes},
  booktitle={International Conference on Learning Representations},
  year={2020},
  url={https://openreview.net/forum?id=HygOjhEYDH}
}

@inproceedings{durkan2019nsf,
 author = {Durkan, Conor and Bekasov, Artur and Murray, Iain and Papamakarios, George},
 booktitle = {Advances in Neural Information Processing Systems},
 publisher = {Curran Associates, Inc.},
 title = {Neural Spline Flows},
 url = {https://proceedings.neurips.cc/paper_files/paper/2019/file/7ac71d433f282034e088473244df8c02-Paper.pdf},
 volume = {32},
 year = {2019}
}

@article{su2024roformer,
author = {Su, Jianlin and Ahmed, Murtadha and Lu, Yu and Pan, Shengfeng and Bo, Wen and Liu, Yunfeng},
title = {{RoFormer}: Enhanced transformer with Rotary Position Embedding},
year = {2024},
issue_date = {Feb 2024},
volume = {568},
issn = {0925-2312},
doi = {10.1016/j.neucom.2023.127063},
journal = {Neurocomputing},
month = feb,
}

@inproceedings{perez2018film,
  title={{FiLM}: Visual reasoning with a general conditioning layer},
  author={Perez, Ethan and Strub, Florian and De Vries, Harm and Dumoulin, Vincent and Courville, Aaron},
  booktitle={Proceedings of the AAAI conference on artificial intelligence},
  volume={32},
  year={2018},
  DOI={10.1609/aaai.v32i1.11671},
}

@misc{johnson2023mimicived,
  author = {Johnson, Alistair and Bulgarelli, Lucas and Pollard, Tom and Celi, Leo Anthony and Mark, Roger and Horng, Steven},
  title = {{MIMIC-IV-ED}},
  publisher = {{PhysioNet}},
  year = {2023},
  month = jan,
  note = {Version 2.2},
  doi = {10.13026/5ntk-km72},
}

@misc{lee2026representation,
      title={Representation Before Training: A Practical Benchmark for Generative Medical Event Model Tokenization}, 
      author={Inhyeok Lee and Luke Solo and Michael C. Burkhart and Bashar Ramadan and Sahil Sethi and Sarah Jabbour and William F. Parker and Brett K. Beaulieu-Jones},
      year={2026},
      eprint={2604.16775},
      archivePrefix={arXiv},
      primaryClass={cs.LG},
      url={https://arxiv.org/abs/2604.16775}, 
}

@article {mccann2026continuous,
	author = {McCann, Kent A and Shin, Ikgyu and Li, Huan and White, Davis and Melnick, Edward R and Iscoe, Mark and Loza, Andrew J},
	title = {Continuous Value Tokenization Improves Medical Event Foundation Models},
	elocation-id = {2026.08.04.26359713},
	year = {2026},
	doi = {10.64898/2026.08.04.26359713},
	publisher = {Cold Spring Harbor Laboratory Press},
	journal = {medRxiv}
}

@misc{guo2026tokenization,
      title={Tokenization Tradeoffs in Structured {EHR} Foundation Models}, 
      author={Lin Lawrence Guo and Santiago Eduardo Arciniegas and Joseph Jihyung Lee and Adam Paul Yan and George Tomlinson and Jason Fries and Lillian Sung},
      year={2026},
      eprint={2603.15644},
      archivePrefix={arXiv},
      primaryClass={cs.LG},
      url={https://arxiv.org/abs/2603.15644}, 
}

@misc{alattrach2025rethinking,
      title={Rethinking Tokenization for Clinical Time Series: When Less is More}, 
      author={{Al Attrach}, Rafi and Rajna Fani and David Restrepo and Yugang Jia and Leo Anthony Celi and Peter Schüffler},
      year={2025},
      eprint={2512.05217},
      archivePrefix={arXiv},
      primaryClass={cs.LG},
      url={https://arxiv.org/abs/2512.05217}, 
}

@article{shmatko2025delphi,
  title={Learning the natural history of human disease with generative transformers},
  author={Shmatko, Artem and Jung, Alexander Wolfgang and Gaurav, Kumar and Brunak, S{\o}ren and Mortensen, Laust Hvas and Birney, Ewan and Fitzgerald, Tom and Gerstung, Moritz},
  journal={Nature},
  volume={647},
  number={8088},
  pages={248--256},
  year={2025},
  publisher={Nature Publishing Group UK, London}
}

@misc{waxler2025generative,
      title={Generative Medical Event Models Improve with Scale}, 
      author={Shane Waxler and Paul Blazek and Davis White and Daniel Sneider and Kevin Chung and Mani Nagarathnam and Patrick Williams and Hank Voeller and Karen Wong and Matthew Swanhorst and Sheng Zhang and Naoto Usuyama and Cliff Wong and Tristan Naumann and Hoifung Poon and Andrew Loza and Daniella Meeker and Seth Hain and Rahul Shah},
      year={2025},
      eprint={2508.12104},
      archivePrefix={arXiv},
      primaryClass={cs.LG},
      url={https://arxiv.org/abs/2508.12104}, 
}

@inproceedings{mcdermott2023esgpt,
 author = {McDermott, Matthew and Nestor, Bret and Argaw, Peniel and Kohane, Isaac S},
 booktitle = {Advances in Neural Information Processing Systems},
 doi = {10.52202/075280-1057},
 pages = {24322--24334},
 publisher = {Curran Associates, Inc.},
 title = {{Event Stream GPT}: A Data Pre-processing and Modeling Library for Generative, Pre-trained Transformers over Continuous-time Sequences of Complex Events},
 volume = {36},
 year = {2023}
}

@misc{pang2025cehrxgpt,
      title={{CEHR-XGPT}: A Scalable Multi-Task Foundation Model for Electronic Health Records},
      author={Chao Pang and Jiheum Park and Xinzhuo Jiang and Nishanth Parameshwar Pavinkurve and Krishna S. Kalluri and Shalmali Joshi and Noémie Elhadad and Karthik Natarajan},
      year={2025},
      eprint={2509.03643},
      archivePrefix={arXiv},
      primaryClass={cs.LG},
      url={https://arxiv.org/abs/2509.03643}, 
}

@InProceedings{pang2021cehrbert,
  title = 	 {{CEHR-BERT}: Incorporating temporal information from structured {EHR} data to improve prediction tasks},
  author =       {Pang, Chao and Jiang, Xinzhuo and Kalluri, Krishna S. and Spotnitz, Matthew and Chen, RuiJun and Perotte, Adler and Natarajan, Karthik},
  booktitle = 	 {Proceedings of Machine Learning for Health},
  pages = 	 {239--260},
  year = 	 {2021},
  volume = 	 {158},
  series = 	 {Proceedings of Machine Learning Research},
  month = 	 {04 Dec},
  publisher =    {PMLR},
  url = 	 {https://proceedings.mlr.press/v158/pang21a.html},
}

@article{kraljevic2024foresight,
  title={Foresight—a generative pretrained transformer for modelling of patient timelines using electronic health records: a retrospective modelling study},
  author={Kraljevic, Zeljko and Bean, Dan and Shek, Anthony and Bendayan, Rebecca and Hemingway, Harry and Yeung, Joshua Au and Deng, Alexander and Balston, Alfred and Ross, Jack and Idowu, Esther and others},
  journal={The Lancet Digital Health},
  volume={6},
  number={4},
  pages={e281--e290},
  year={2024},
  publisher={Elsevier}
}

@misc{zhang2025exploring,
      title={Exploring Scaling Laws for {EHR} Foundation Models}, 
      author={Sheng Zhang and Qin Liu and Naoto Usuyama and Cliff Wong and Tristan Naumann and Hoifung Poon},
      year={2025},
      eprint={2505.22964},
      archivePrefix={arXiv},
      primaryClass={cs.CL},
      url={https://arxiv.org/abs/2505.22964}, 
}

@inproceedings{steinberg2024motor,
  title={{MOTOR}: A time-to-event foundation model for structured medical records},
  author={Steinberg, Ethan and Fries, Jason and Xu, Yizhe and Shah, Nigam},
  booktitle={International Conference on Learning Representations},
  volume={2024},
  pages={41038--41077},
  year={2024}
}

@misc{fallahpour2024ehrmamba,
      title={{EHRMamba}: Towards Generalizable and Scalable Foundation Models for Electronic Health Records}, 
      author={Adibvafa Fallahpour and Mahshid Alinoori and Wenqian Ye and Xu Cao and Arash Afkanpour and Amrit Krishnan},
      year={2024},
      eprint={2405.14567},
      archivePrefix={arXiv},
      primaryClass={cs.LG},
      url={https://arxiv.org/abs/2405.14567}, 
}

@misc{im2025labtop,
      title={{LabTOP}: A Unified Model for Lab Test Outcome Prediction on Electronic Health Records}, 
      author={Sujeong Im and Jungwoo Oh and Edward Choi},
      year={2025},
      eprint={2502.14259},
      archivePrefix={arXiv},
      primaryClass={cs.LG},
      url={https://arxiv.org/abs/2502.14259}, 
}

@article{yang2023transformehr,
  title={{TransformEHR}: transformer-based encoder-decoder generative model to enhance prediction of disease outcomes using electronic health records},
  author={Yang, Zhichao and Mitra, Avijit and Liu, Weisong and Berlowitz, Dan and Yu, Hong},
  journal={Nature communications},
  volume={14},
  number={1},
  pages={7857},
  year={2023},
  publisher={Nature Publishing Group UK, London}
}

@article{gadd2026survivehr,
  title={{SurvivEHR}: a competing risks, time-to-event foundation model for multiple long-term conditions from primary care electronic health records},
  author={Gadd, Charles and Gokhale, Krishna and Acharya, Aditya and Cooper, Jennifer and Crowe, Francesca and Fitzsimmons, Leah and Jackson, Thomas and Nirantharakumar, Krishnarajah and Yau, Christopher},
  journal={NPJ digital medicine},
  volume={9},
  pages={546},
  year={2026},
  publisher={Nature Publishing Group UK, London},
  doi     = {10.1038/s41746-026-02709-z}
}

@inproceedings{golkar2023xval,
title={{xVal}: A Continuous Number Encoding for Large Language Models},
author={Siavash Golkar and Mariel Pettee and Michael Eickenberg and Alberto Bietti and Miles Cranmer and Geraud Krawezik and Francois Lanusse and Michael McCabe and Ruben Ohana and Liam Parker and Bruno R{\'e}galdo-Saint Blancard and Tiberiu Tesileanu and Kyunghyun Cho and Shirley Ho},
booktitle={NeurIPS 2023 AI for Science Workshop},
year={2023},
url={https://openreview.net/forum?id=KHDMZtoF4i}
}

@article{gneiting2007crps,
author = {Gneiting, Tilmann and Raftery, Adrian E},
title = {Strictly Proper Scoring Rules, Prediction, and Estimation},
journal = {Journal of the American Statistical Association},
volume = {102},
number = {477},
pages = {359--378},
year = {2007},
publisher = {Taylor \& Francis},
doi = {10.1198/016214506000001437},
}

@misc{loza2025multivariategpt,
      title={{multivariateGPT}: a decoder-only transformer for multivariate categorical and numeric data}, 
      author={Andrew J. Loza and Jun Yup Kim and Shangzheng Song and Yihang Liu and Joseph J. Y. Sung and R Andrew Taylor and Dennis L. Shung},
      year={2025},
      eprint={2505.21680},
      archivePrefix={arXiv},
      primaryClass={cs.LG},
      url={https://arxiv.org/abs/2505.21680}, 
}

@article{steinberg2021clmbr,
title = {Language models are an effective representation learning technique for electronic health record data},
journal = {Journal of Biomedical Informatics},
volume = {113},
pages = {103637},
year = {2021},
issn = {1532-0464},
doi = {10.1016/j.jbi.2020.103637},
author = {Ethan Steinberg and Ken Jung and Jason A. Fries and Conor K. Corbin and Stephen R. Pfohl and Nigam H. Shah},
}

@misc{guo2026porter,
      title={{PORTER}: Language-Grounded Event Representations for Portable Structured {EHR} Foundation Models}, 
      author={Lin Lawrence Guo and Adam Paul Yan and Emily Vettese and Lillian Sung},
      year={2026},
      eprint={2606.24102},
      archivePrefix={arXiv},
      primaryClass={cs.CL},
      url={https://arxiv.org/abs/2606.24102}, 
}

@inproceedings{kang2026timeconditioned,
title={Time-Conditioned Foreseeing: An {EHR}-Specific Foundation Model for Irregular Dynamics and Calendrical Time},
author={Bong Gyun Kang and Junyong Ahn and Hyeongrok Han and Sungroh Yoon},
booktitle={Forty-third International Conference on Machine Learning},
year={2026},
url={https://openreview.net/forum?id=IalpB5Mzaz}
}

@inproceedings{
montgomery2026numeric,
title={How Should Transformers Encode Numeric Values in Electronic Health Records?},
author={Maria Elkj{\ae}r Montgomery and Christian Igel and Mikkel Fruelund Odgaard and Martin Sillesen and Mads Nielsen},
booktitle={Forty-third International Conference on Machine Learning},
year={2026},
url={https://openreview.net/forum?id=YzlscRoNUj}
}

@article{ferro2014fair,
author = {Ferro, Christopher A T},
title = {Fair Scores for Ensemble Forecasts},
journal = {Quarterly Journal of the Royal Meteorological Society},
volume = {140},
number = {683},
pages = {1917--1923},
year = {2014},
doi = {10.1002/qj.2270}
}

@inproceedings{press2017using,
title = "Using the Output Embedding to Improve Language Models",
author = "Press, Ofir  and
  Wolf, Lior",
booktitle = "Proceedings of the 15th Conference of the {E}uropean Chapter of the {A}ssociation for {C}omputational {L}inguistics: Volume 2, Short Papers",
year = "2017",
url = "https://aclanthology.org/E17-2025/",
pages = "157--163",
}

@misc{dong2024flexattention,
      title={{Flex Attention}: A Programming Model for Generating Optimized Attention Kernels}, 
      author={Juechu Dong and Boyuan Feng and Driss Guessous and Yanbo Liang and Horace He},
      year={2024},
      eprint={2412.05496},
      archivePrefix={arXiv},
      primaryClass={cs.LG},
      url={https://arxiv.org/abs/2412.05496}, 
}
\bibliographystyle{icml2026}

\newpage
\appendix
\onecolumn

\section{ETHOS-flex implementation details}\label{app:method-details}

\subsection{Input representations}\label{app:input-details}

\paragraph{Code embeddings.}
Each clinical code is associated with a textual description, such as the name of a laboratory test, diagnosis, or medication. We encode each description once using the frozen Qwen3-Embedding-4B model, denoting its output by $\psi(c)$. A learned linear projection maps this vector to the model width $d$:
\begin{equation}
  E[c]=W_E \psi(c).
\end{equation}
Thus, the code embedding is not a free parameter for each code; only the projection $W_E$ is learned. The text encoder and its output embeddings remain frozen during training.

\paragraph{Value encoding and FiLM.}
Clinical measurements span a wide range of magnitude and may be positive, negative, or zero. We therefore first represent their magnitude on a logarithmic scale:
\begin{equation}
y(v)=\log_{10}|v|,
\end{equation}
clipped to $[-9,9]$. We then construct a fixed multiscale encoding that combines periodic features of the log-magnitude with separate indicators for the sign and zero values:
\begin{equation}
\phi(v)=
\left[
\sin\left(\frac{2\pi y(v)}{P_k}\right),
\cos\left(\frac{2\pi y(v)}{P_k}\right)
\right]_{k=1}^{32}
\oplus
[\operatorname{sign}(v),\mathbb{1}[v=0]],
\end{equation}
where $\oplus$ denotes concatenation and the periods $P_k$ are geometrically spaced between $20$ and $5\times10^{-3}$ base-10 log units. The different periods allow the model to capture both broad and fine-grained differences in magnitude. This fixed encoding requires no cohort-specific normalization or value quantiles.

Following \citet{perez2018film}, a two-layer MLP with one hidden GELU layer of width $d$ maps the concatenation of the code embedding and value encoding to feature-wise scale and shift parameters:
\begin{equation}
  [\gamma_i,\beta_i]
  =\operatorname{MLP}\bigl(E[c_i]\oplus\phi(v_i)\bigr),
  \qquad
  x_i=(1+\gamma_i)\odot E[c_i]+\beta_i.
\end{equation}
For events without a numerical value, we set $x_i=E[c_i]$.

\paragraph{Continuous-time RoPE.}
To represent irregular event times, we apply rotary position embeddings (RoPE) \citep{su2024roformer} using each event's absolute age $t_i$ rather than its position in the sequence. For the $j$-th pair of query and key dimensions, the rotation angle is
\begin{equation}
  \alpha_{ij}=\frac{2\pi t_i}{P_j},
\end{equation}
where the $d_h/2$ periods $P_j$ of an attention head with dimension $d_h$ are spaced geometrically from 10 minutes to 100 years. This range provides sensitivity to temporal relationships at different scales, from short intervals to long-term dependencies. Because the relative rotation between two events depends only on their time difference, attention can capture temporal proximity independently of the number of intervening events. To avoid numerical precision loss when computing angles for large patient ages, we compute them in double precision and reduce them modulo $2\pi$ before applying the rotations.

\paragraph{Static context.}
Each patient's events are preceded by a static context $s$ with the attributes used by ETHOS \citep{renc2025ares}: sex, race, marital status, BMI decile, and age. Age is split into two positions, one for its decade and one for the year within the decade, so $s$ occupies six positions. Despite the name, age, marital status, and BMI change over time. They are therefore evaluated at the start of each training window or prompt, which may lie partway through the record, with marital status and BMI taking their most recent value up to that point. The static positions are embedded like any other code, from their textual descriptions, and with continuous value inputs both age positions also carry the exact age in years as their value. For the continuous-time RoPE, all six positions are placed at $t=0$, that is, at birth.

\subsection{Conditional output distributions}\label{app:output-details}

\paragraph{Code distribution.}
We predict the next clinical code using a categorical distribution over the vocabulary:
\begin{equation}
  p(c\mid h)=\operatorname{softmax}_{c}\!\left(E[c]^\top W_c h\right).
\end{equation}
The output weights are tied to the input code embeddings, so that the same representations are used to encode observed codes and score candidate predictions.

\paragraph{Time distribution.}
We model inter-event times as a mixture of a point mass at zero and a continuous density over positive gaps. The point mass captures simultaneous events, while positive gaps are modeled using a conditional normalizing flow based on rational-quadratic splines, following FlexTPP \citep{draxler2025flextpp}. This parameterization can capture flexible distributions while supporting tractable likelihood evaluation and efficient sampling.

The continuous distribution is obtained by transforming a standard normal variable. For an observed log gap, a learned location and positive scale standardize the value, and a strictly increasing spline $g$ maps it to the standard normal distribution. In the generative direction, sampling from the standard normal followed by the inverse transformation gives:
\begin{equation}
  z\sim\mathcal{N}(0,1),\qquad
  \Delta t=\exp\left(\mu+\sigma g^{-1}(z)\right).
\end{equation}
The resulting transformation defines the conditional density $f(\Delta t\mid c,h)$, whose likelihood can be evaluated using the change-of-variables formula.

We parameterize $g$ using the rational-quadratic spline of \citet{durkan2019nsf}, with $K=16$ bins on $[-4,4]$ and identity tails outside this interval. Boundary derivatives are fixed to one to ensure smooth transitions. Together with $\mu$ and $\sigma$, the transformation has $3K+1=49$ parameters: one location, one positive scale (parameterized through a softplus), $K$ bin widths, $K$ bin heights, and $K-1$ interior derivatives.

The zero-gap probability $\pi$ and continuous-density parameters $\theta$ are predicted jointly from the hidden state $h\in\mathbb{R}^d$ and predicted code embedding $E[c]$:
\begin{equation}
  [\operatorname{logit}\pi,\theta]
  =
  \operatorname{MLP}_{\mathrm{time}}
  \bigl(h\oplus E[c]\bigr).
\end{equation}
The network has two hidden GELU layers of width 768.

\paragraph{Value distribution.}
Unlike inter-event times, numerical measurements are not available for every event. We therefore predict whether a value is present and, conditional on its presence, model its distribution. Both predictions are conditioned on the patient history, predicted code, and sampled inter-event time:
\begin{equation}
  \bigl[\operatorname{logit}\rho,\theta'\bigr]
  =
  \operatorname{MLP}_{\mathrm{value}}
  \bigl(h\oplus E[c]\oplus\tau(\Delta t)\bigr),
\end{equation}
where $\rho$ is the probability that a value is present and $\tau$ is a sinusoidal encoding of the inter-event time,
\begin{equation}
  \tau(\Delta t)=
  \left[
    \sin\left(\frac{\Delta t}{T_k}\right),
    \cos\left(\frac{\Delta t}{T_k}\right)
  \right]_{k=1}^{d/2},
\end{equation}
with the $d/2$ timescales $T_k$ spaced geometrically from $10^{-5}$ to $10^3$ days. The MLP has the same architecture as $\operatorname{MLP}_{\mathrm{time}}$.

For events with an observed value, we apply the same spline-flow parameterization as for inter-event times, using the signed logarithmic transformation
\begin{equation}
  w(v)=\operatorname{sign}(v)\ln(1+|v|),
\end{equation}
which accommodates both positive and negative values while compressing large magnitudes. The transformation is standardized using a predicted location $\mu'$ and positive scale $\sigma'$, then mapped to a standard normal distribution through a strictly increasing rational-quadratic spline $g'$. The parameters $\theta'$ comprise $\mu'$, $\sigma'$, and the spline parameters, defining the conditional density $q(v\mid\Delta t,c,h)$.

\subsection{Training loss}\label{app:loss-details}

We train the model by minimizing the negative log-likelihood of the next event under Equation~\ref{eq:event-factorization}. Let $\mathcal{I}$ denote the set of prediction targets in a training window, and write $\pi_i$, $f_i$, $\rho_i$, and $q_i$ for the distributions predicted for event $i$ from $h_{i-1}$. Taking the negative logarithm of the factorized likelihood, with the mixtures in Equations~\ref{eq:time-mixture} and~\ref{eq:value-mixture}, and averaging over $\mathcal{I}$ gives the sum of five terms,
\begin{equation}
  \mathcal{L}
  =\mathcal{L}_{\mathrm{code}}
  +\mathcal{L}_{\mathrm{zero}}
  +\mathcal{L}_{\mathrm{gap}}
  +\mathcal{L}_{\mathrm{ind}}
  +\mathcal{L}_{\mathrm{value}},
  \label{eq:training-loss}
\end{equation}
for code prediction, zero-gap prediction, the positive-gap density, value-presence prediction, and the conditional value density:
\begin{align}
  \mathcal{L}_{\mathrm{code}}
  &=-\frac{1}{|\mathcal{I}|}\sum_{i\in\mathcal{I}}\log p(c_i\mid h_{i-1}),\\
  \mathcal{L}_{\mathrm{zero}}
  &=-\frac{1}{|\mathcal{I}|}\sum_{i\in\mathcal{I}}
  \begin{cases}
    \log\pi_i & \text{if }\Delta t_i=0,\\
    \log(1-\pi_i) & \text{otherwise},
  \end{cases}\\
  \mathcal{L}_{\mathrm{gap}}
  &=-\frac{1}{|\mathcal{I}|}\sum_{i\in\mathcal{I}}
  \begin{cases}
    \log f_i(\Delta t_i) & \text{if }\Delta t_i>0,\\
    0 & \text{otherwise},
  \end{cases}\\
  \mathcal{L}_{\mathrm{ind}}
  &=-\frac{1}{|\mathcal{I}|}\sum_{i\in\mathcal{I}}
  \begin{cases}
    \log\rho_i & \text{if }v_i\neq\no,\\
    \log(1-\rho_i) & \text{otherwise},
  \end{cases}\\
  \mathcal{L}_{\mathrm{value}}
  &=-\frac{1}{|\mathcal{I}|}\sum_{i\in\mathcal{I}}
  \begin{cases}
    \log q_i(v_i) & \text{if }v_i\neq\no,\\
    0 & \text{otherwise}.
  \end{cases}
\end{align}
All terms are summed with equal weights. The density terms contribute only when a positive gap or an observed value is present, but are normalized by the number of all prediction targets rather than the number of observed gaps or values.

\subsection{Training setup}\label{app:training-details}

Every model is a decoder-only Transformer with pre-normalization and GELU feed-forward layers of inner width $4d$. Each training window of 2,048 positions starts at a random event in the training records, which may lie partway through a patient's record, and is filled with the remaining events of that patient followed by the records of consecutive patients. Every patient's events in the window, including those of the first patient, are preceded by that patient's static context (Appendix~\ref{app:input-details}), and the window is cut off once it is full. Attention is masked so that an event attends only to earlier events and to the static context of its own patient. We optimize with AdamW ($\beta=(0.9,0.95)$, weight decay 0.1) and clip gradients at a norm of 1.0. Each optimizer step uses 512 windows, about 1.05 million positions, obtained by accumulating gradients over several micro-batches. The learning rate is warmed up linearly over 5,000 steps to $6\times10^{-4}$, decayed by a cosine schedule to $10^{-5}$ at step 100,000, and held constant thereafter. Dropout of 0.3 is applied to the outputs of the attention and feed-forward layers. Training runs for at most 200,000 steps and stops early once the validation loss, evaluated every 2,000 steps, has not improved for ten evaluations; we use the checkpoint with the lowest validation loss. The validation set consists of the last training patients, about six million positions in the model's own tokenization, cut at a patient boundary and kept separate from all training windows.

\subsection{Discrete representations and layout controls}\label{app:discrete-details}

\paragraph{Decoding discrete outputs.}
For discrete value outputs, a predicted decile is converted to a numerical measurement by sampling uniformly from the training values of the corresponding code that fall within that decile. Since subsequent model inputs use only the decile, this draw does not affect the remainder of the generated trajectory. For lab result anticipation, we instead compute probabilities for each clinical value range by weighting each decile probability by the empirical fraction of training values of the corresponding code within that decile that fall within the respective value range. For discrete time outputs, the generated clock advances by the mean training-set gap of the predicted interval, and not at all for the ``no gap'' class. Gaps of six months or more, for which ETHOS repeats the six-month interval token, form a single class in the fused layout and advance the clock by the mean training-set gap of that class.

\paragraph{Factorized layout controls.}
In the factorized controls, an event's gap, code, and value occupy successive sequence positions, in this order, as in ETHOS. Gap positions are omitted for zero gaps, and value positions are omitted when no measurement is present, so an event takes one to three positions. The code position reads the code embedding $E[c]$. A discrete gap or value position reads a learned embedding of its class. A continuous gap position reads a linear projection of $\ln\Delta t$, and a continuous value position a linear projection of the value encoding $\phi(v)$ (Appendix~\ref{app:input-details}). Each position also adds a learned embedding of its type (gap, code or value).

Each position predicts the attribute at the next position with the corresponding distribution of the fused model. The last position of an event predicts the gap to the next event, including the point mass at zero or the ``no gap'' class, and also its code when that gap has no position. A gap position predicts the code, and a code position predicts the value. With discrete time, the positions of an event share a learned embedding of the event's index in the window. With continuous time, they share the event's timestamp as their RoPE coordinate. 

With discrete time and values, the factorized layout corresponds to \ethost{}, except that the output head imposes the order of the gap, code and value rather than the model learning it, and that the positions of an event share one learned position embedding and are told apart by a learned type embedding.

\paragraph{History-matched fused controls.}
The history-matched fused models are trained separately from those with the full history. Each training window is filled with the same events as a factorized window. Generation uses the same budget: once the events in the context would take more positions than the factorized layout would use, the oldest events are removed as in Appendix~\ref{app:inference-efficiency}.

\subsection{Efficient batched inference}\label{app:inference-efficiency}

\paragraph{Key--value caching.}
We cache attention keys and values so that each decoding step processes only the newly generated event. When the context window is full, we remove the 64 oldest events and encode the remaining window again, as in \citet{solo2026scope}, so that the window is re-encoded only once every 64 generated events rather than at every step. The cached keys and values therefore always equal those of the current window encoded from scratch, as in training. Static context is always retained.

\paragraph{Prefix sharing.}
Tasks with identical prompts share their generated trajectories. Each distinct prompt is encoded once, and its cached keys and values are copied across the 100 independent trajectories. A trajectory is stopped only when all tasks associated with its prompt have been decided.

\paragraph{Batching.}
A single sample's 100 trajectories are too few to use a GPU efficiently, so we generate the trajectories of many samples together, up to 1,024 per batch. Prompts differ in length, so we sort them by length before batching to minimize padding. Each prompt is padded on the left, with a mask that excludes the padding from attention, so that the most recent event of every trajectory is in the same column and all trajectories can be extended by one event per step. Trajectories end at different times. Removing a finished trajectory requires copying the cache of the remaining ones, so finished trajectories are removed together once they make up at least a quarter of the batch. If a batch runs out of GPU memory, it is split in half and retried, and the smaller batch size is then used by all workers on that GPU.

\paragraph{Requeueing.}
A batch runs until its longest trajectory ends, and a decoding step costs almost as much for a few active trajectories as for a full batch. Without intervention, a few long trajectories would therefore keep a nearly empty batch running. Once a batch has run for at least 64 steps and fewer than a quarter of its trajectories are still active, we pause the remaining trajectories and return them to the queue, where they continue in a later batch together with new prompts. A paused trajectory resumes from exactly the window it had, and its time limit is still measured from its original prompt, so the generated trajectory does not depend on which batch it runs in.

\section{Data, splits and evaluation protocol}\label{app:data}

\paragraph{Cohort and splits.} We use MIMIC-IV v2.2 \citep{johnson2023mimiciv} with its emergency department module \citep{johnson2023mimicived}, converted to MEDS \citep{mcdermott2026meds}. Patients are split at random into 90\% for training and 10\% for testing. Table~\ref{tab:cohort} gives the size of both splits. The fused layout of \ethosflex{} takes 2.25 times fewer positions than the ETHOS tokenization of the same records, and 1.85 times fewer than that of \ethost{}.

\begin{table}[h]
\centering
\footnotesize
\setlength{\tabcolsep}{4pt}
\begin{tabular}{lrr}
\toprule
& Train & Test \\
\midrule
Patients & 269,741 & 29,971 \\
MEDS events & 158.0M & 17.7M \\
Positions, ETHOS & 324.7M & 36.3M \\
Positions, \ethost{} & 267.5M & 29.9M \\
Positions, \ethosflex{} & 144.4M & 16.1M \\
ED visits (patients) & 382,614 (184,916) & 42,473 (20,588) \\
Hospital admissions (patients) & 388,254 (162,557) & 42,977 (18,176) \\
ICU stays (patients) & 65,816 (45,846) & 7,365 (5,074) \\
\bottomrule
\end{tabular}
\caption{Size of the training and test splits. Positions count the tokens of each tokenization's timelines, without the static context. All tokenizations follow the preprocessing of ETHOS \citep{renc2025ares}, which removes some codes, such as infusions and medication starts, so \ethosflex{} has fewer positions than there are MEDS events.}
\label{tab:cohort}
\end{table}

\paragraph{Clinical outcome tasks.} The six tasks follow ETHOS \citep{renc2024ethos,renc2025ares}. At the end of ED triage, \emph{ED hospitalization} asks whether the ED visit leads to an inpatient admission: as in ETHOS, the observed label is the hospital stay that MIMIC-IV-ED links to the visit, and a generated trajectory counts as positive if it reaches an admission within three days, and \emph{ED critical outcome} whether the patient is admitted to the ICU or dies within 12 hours. At a hospital admission, \emph{hospital mortality} asks whether the patient dies before discharge, and \emph{ICU admission} whether the patient is admitted to the ICU before discharge, a death before reaching the ICU counting as positive. At an ICU admission, \emph{ICU mortality} asks whether the patient dies before leaving the ICU. At a discharge alive, \emph{readmission} asks whether the patient is readmitted or dies within 30 days. As in ETHOS, a discharge is excluded only if it directly follows a death. The 42,155 readmission samples exceed the 42,139 admissions that end alive by 16: 11 discharges follow an in-hospital death, overlapping stays add 7, and 2 admissions have no recorded discharge. Trajectories are generated up to the task's window, and up to 30 days for the three tasks that start at an admission, which, as in ETHOS, are asked about the whole stay.

\paragraph{The first-day SOFA score.}\label{app:generation-details}
As in ETHOS \citep{renc2025ares}, every ICU admission is followed by a SOFA token and the stay's first-day SOFA score, discretized into ten equal-width bins over its range. This holds in all models, including those with continuous values. The score is computed over the first 24 hours of the stay but is recorded at the ICU admission, so a prompt ending within that period would read information about laboratory measurements that have not yet been recorded. Following ETHOS, the ICU mortality prompt ends before the score, which the model then generates. For the other prompts that end within the first 24 hours of an ICU stay, including all lab forecasting prompts, we retain the SOFA token but replace the recorded bin with one drawn from the model's predicted distribution over the bins, given the history up to the SOFA token. Each trajectory draws its own bin, as it would if it generated the score. During training, as in ETHOS, the events of the first 24 hours can attend to the recorded score.

\paragraph{Lab forecasting.}
The four tasks use the SOFA-based thresholds for creatinine, bilirubin and platelets, and the normal range for white blood cells, following \citet{hur2024genhpf} (Table~\ref{tab:lab-thresholds}). If none of a sample's trajectories generates the target measurement within the forecasting window, we assign a uniform class distribution, retaining all samples in the evaluation. This fallback is rare: each model generates the target measurement in at least one trajectory for at least 99.4\% of each task's samples. The share of trajectories that generate it, and so contribute to a sample's class distribution, is 46--74\% per task for ETHOS, 45--72\% for \ethost{} and 50--77\% for \ethosflex{}.

\paragraph{Lab result anticipation.}
The five tasks define four clinical value ranges---normal, mild, moderate and severe---using the thresholds of \citet{wornow2023ehrshot} (Table~\ref{tab:lab-thresholds}). MIMIC-IV records glucose in mg/dL, so we convert the published glucose thresholds from mmol/L. The prompt consists of all events before the target's timestamp, followed by the results preceding the target at that timestamp, with their recorded codes and times but with values drawn from the model one at a time, each conditioned on the preceding draws. The target's probabilities for the respective value ranges are read at its own position and averaged over 16 such draws. Conditional on the target carrying a value, the probability that it falls within a range with boundaries $(a,b]$ is computed from the value-flow cumulative distribution:
\begin{equation}
  P(a<v\leq b)
  =
  \Phi\!\left(g_{\theta'}(w(b))\right)
  -
  \Phi\!\left(g_{\theta'}(w(a))\right),
\end{equation}
where $\Phi$ is the standard normal cumulative distribution function.

\begin{table}[h]
\centering
\footnotesize
\setlength{\tabcolsep}{4pt}
\begin{tabular}{llll}
\toprule
Task & Measurement & Unit & Classes \\
\midrule
\multicolumn{4}{l}{\emph{Lab forecasting} (mean value 24--36 hours after ICU admission)} \\
Creatinine & Creatinine & mg/dL &
  $<1.2$, $1.2\leq v<2$, $2\leq v<3.5$,
  $3.5\leq v<5$, $\geq 5$ \\
Bilirubin & Total bilirubin & mg/dL &
  $<1.2$, $1.2\leq v<2$, $2\leq v<6$,
  $6\leq v<12$, $\geq 12$ \\
Platelets & Platelets & $10^3/\mu$L &
  $\geq 150$, $100\leq v<150$, $50\leq v<100$,
  $20\leq v<50$, $<20$ \\
White blood cells & White blood cells & $10^3/\mu$L &
  $<4$, $4\leq v\leq 12$, $>12$ \\
\midrule
\multicolumn{4}{l}{\emph{Lab result anticipation} (next recorded result)} \\
Thrombocytopenia & Platelets & $10^3/\mu$L &
  $\geq 150$, $100\leq v<150$, $50\leq v<100$, $<50$ \\
Hyperkalemia & Potassium & mmol/L &
  $\leq 5.5$, $5.5<v\leq 6$, $6<v\leq 7$, $>7$ \\
Hypoglycemia & Glucose & mg/dL &
  $\geq 70.3$, $63.1\leq v<70.3$, $54.0\leq v<63.1$, $<54.0$ \\
Hyponatremia & Sodium & mmol/L &
  $\geq 135$, $130\leq v<135$, $125\leq v<130$, $<125$ \\
Anemia & Hemoglobin & g/dL &
  $\geq 12$, $11\leq v<12$, $7\leq v<11$, $<7$ \\
\bottomrule
\end{tabular}
\caption{Clinical value ranges for the laboratory tasks, ordered from normal to most severe, except for white blood cells, which are ordered as low, normal and high. Hemoglobin thresholds are expressed in g/dL, converted from the EHRSHOT thresholds in g/L, and glucose thresholds in mg/dL, converted from the EHRSHOT thresholds of 3.9, 3.5 and 3~mmol/L.}
\label{tab:lab-thresholds}
\end{table}

\paragraph{Evaluation samples.} Every task is evaluated on all of its samples among the test patients. Table~\ref{tab:task-counts} gives the number of samples, patients and positive or per-class samples of every task.

\begin{table}[h]
\centering
\footnotesize
\setlength{\tabcolsep}{3pt}
\begin{tabular}{lrrl}
\toprule
Task & Samples & Patients & Positives / classes \\
\midrule
ED hospitalization & 42,472 & 20,588 & 20,333 \\
ED critical outcome & 42,472 & 20,588 & 2,490 \\
Hospital mortality & 42,977 & 18,176 & 838 \\
ICU admission & 42,977 & 18,176 & 6,806 \\
ICU mortality & 7,365 & 5,074 & 532 \\
Readmission & 42,155 & 17,824 & 9,224 \\
\midrule
Creatinine & 3,612 & 2,790 & 2102/734/430/174/172 \\
Bilirubin & 997 & 868 & 584/133/177/54/49 \\
Platelets & 3,297 & 2,576 & 2077/693/402/107/18 \\
White blood cells & 3,281 & 2,566 & 139/1951/1191 \\
\midrule
Thrombocytopenia & 317,410 & 23,065 & 240188/39315/22580/15327 \\
Hyperkalemia & 336,620 & 22,504 & 326857/5533/3022/1208 \\
Hypoglycemia & 292,074 & 22,581 & 285504/3544/1778/1248 \\
Hyponatremia & 319,527 & 22,435 & 271972/37472/8203/1880 \\
Anemia & 326,841 & 23,110 & 115691/47085/157458/6607 \\
\bottomrule
\end{tabular}
\caption{Evaluation samples per task in the test split: positive samples for clinical outcomes and samples per clinical value range for lab forecasting and lab result anticipation, listed in the order of the respective value ranges (for white blood cells: low, normal, high). Hospital mortality and ICU admission samples are admissions, readmission samples discharges alive (Appendix~\ref{app:data}). ICU admission and readmission are composites that include death.}
\label{tab:task-counts}
\end{table}

\paragraph{Temporal fidelity.}\label{app:crps}
For a positive sample, let $x_1,\dots,x_M$ be the $\log_{10}$ times, in days, at which the $M$ trajectories that reach the outcome within the task's horizon reach it, and $y$ the $\log_{10}$ true time. We use the fair CRPS estimator \citep{ferro2014fair},
\begin{equation}
  \mathrm{CRPS}=\frac{1}{M}\sum_{m=1}^{M}\lvert x_m-y\rvert-\frac{1}{2M(M-1)}\sum_{m=1}^{M}\sum_{m'=1}^{M}\lvert x_m-x_{m'}\rvert,
\end{equation}
which is unbiased for the CRPS of the model's distribution of outcome times. The number of reaching trajectories $M$ differs between models and samples. With the empirical distribution of the $M$ times, which divides the second term by $2M^2$, a model would be penalized for reaching the outcome in fewer trajectories, which AUROC already measures. Times below one minute, such as an outcome generated at the prediction time, are set to one minute before taking the logarithm. We compare models on the same samples: the positive samples whose true outcome lies within the task's horizon and that every compared model reaches in at least two trajectories, as the estimator requires. Table~\ref{tab:time-crps} reports these samples, the share of positives each model reaches, and the CRPS per task.

\paragraph{Bootstrap.}
We compute 95\% percentile intervals from 1,000 patient-level Poisson bootstrap draws using a fixed seed. Each patient receives a Poisson(1) weight per draw, shared across all their samples, models and tasks. This ensures that comparisons use the same resamples and accounts for within-patient dependence. For model comparisons, we compute \emph{paired differences}: the AUROC difference between two models in each resample. We report the difference between their point estimates on the original test set and the 95\% percentile interval of the 1,000 bootstrap differences.

\section{Main comparison}\label{app:main}

\subsection{ETHOS reproduction and the \ethost{} baseline}\label{app:reproduction}

\ethost{} differs from ETHOS \citep{renc2025ares} in its width, 512 instead of 768 (eight attention heads instead of twelve, of 64 dimensions each), and in its code tokens: each clinical code is a single token whose embedding is generated from the code's description, where ETHOS splits a code into several tokens with learned embeddings. To separate these two changes, we train ETHOS with its original tokenization at both widths. In Table~\ref{tab:main}, ETHOS at width 512 against \ethost{} isolates the tokenization, and against ETHOS at width 768, its last column, the width. At width 768, ETHOS has 47.5M parameters and takes 63.1 H200 GPU-hours to generate the outcome tasks, with 203.6 generation steps per trajectory, against 22.2M, 43.4 and 200.6 at width 512 (Table~\ref{tab:compute}); it took 38.0 GPU-hours to train, against 29.2. All models use the training and inference setup of Section~\ref{sec:experiments}, and our reproduction differs from ETHOS only in how training windows are formed: ETHOS trains on contiguous windows of the concatenated records, in which events attend across patient boundaries, whereas we fill each window with whole patients and use FlexAttention \citep{dong2024flexattention} to mask attention between them.

\subsection{Task-level results}\label{app:main-results}

Table~\ref{tab:main} gives the clinical outcome AUROC per task and the macro AUROC per laboratory task of ETHOS, \ethost{} and \ethosflex{}, and of ETHOS at width 768, with the mean over each task set and 95\% patient-level bootstrap intervals.

\begin{table}[h]
\centering
\small
\setlength{\tabcolsep}{4pt}
\setlength{\aboverulesep}{0pt}
\setlength{\belowrulesep}{0pt}
\renewcommand{\arraystretch}{1.2}
\begin{tabular}{lccc!{\color{black!35}\vrule width 0.4pt}c}
\toprule
& \multicolumn{3}{c!{\color{black!35}\vrule width 0.4pt}}{Width 512} & Width 768 \\
\cmidrule(lr){2-4}\cmidrule(lr){5-5}
Task & ETHOS & \ethost{} & \ethosflex{} & ETHOS \\
\midrule
\multicolumn{4}{l!{\color{black!35}\vrule width 0.4pt}}{\textit{Clinical outcome AUROC (MC)}} & \\
ED hospitalization & 0.939 {\scriptsize .936--.942} & 0.933 {\scriptsize .930--.936} & \textbf{0.942} {\scriptsize .939--.944} & 0.940 {\scriptsize .937--.942} \\
ED critical outcome & 0.929 {\scriptsize .923--.935} & 0.930 {\scriptsize .923--.936} & \textbf{0.941} {\scriptsize .936--.946} & 0.939 {\scriptsize .932--.944} \\
Hospital mortality & 0.904 {\scriptsize .891--.916} & 0.905 {\scriptsize .893--.916} & \textbf{0.935} {\scriptsize .925--.943} & 0.900 {\scriptsize .888--.912} \\
ICU admission & 0.928 {\scriptsize .925--.932} & 0.927 {\scriptsize .923--.930} & 0.929 {\scriptsize .926--.933} & \textbf{0.931} {\scriptsize .927--.934} \\
Readmission & 0.762 {\scriptsize .755--.769} & 0.756 {\scriptsize .748--.764} & \textbf{0.763} {\scriptsize .755--.770} & \textbf{0.763} {\scriptsize .756--.771} \\
ICU mortality & 0.880 {\scriptsize .864--.895} & 0.882 {\scriptsize .868--.897} & \textbf{0.887} {\scriptsize .872--.902} & 0.879 {\scriptsize .863--.895} \\[2pt]
Mean & 0.890 {\scriptsize .886--.894} & 0.889 {\scriptsize .885--.893} & \textbf{0.899} {\scriptsize .895--.903} & 0.892 {\scriptsize .888--.896} \\
\midrule
\multicolumn{4}{l!{\color{black!35}\vrule width 0.4pt}}{\textit{Lab forecasting: macro AUROC}} & \\
Creatinine & 0.936 {\scriptsize .931--.941} & 0.937 {\scriptsize .932--.942} & \textbf{0.972} {\scriptsize .968--.975} & 0.939 {\scriptsize .934--.944} \\
Bilirubin & 0.886 {\scriptsize .872--.900} & 0.893 {\scriptsize .879--.906} & \textbf{0.937} {\scriptsize .924--.950} & 0.886 {\scriptsize .870--.902} \\
Platelets & 0.945 {\scriptsize .939--.951} & 0.938 {\scriptsize .922--.949} & \textbf{0.958} {\scriptsize .943--.968} & 0.940 {\scriptsize .924--.950} \\
WBC & 0.909 {\scriptsize .898--.919} & 0.906 {\scriptsize .894--.917} & \textbf{0.913} {\scriptsize .901--.923} & 0.907 {\scriptsize .895--.917} \\[2pt]
Mean & 0.919 {\scriptsize .914--.924} & 0.919 {\scriptsize .912--.924} & \textbf{0.945} {\scriptsize .939--.950} & 0.918 {\scriptsize .911--.924} \\
\midrule
\multicolumn{4}{l!{\color{black!35}\vrule width 0.4pt}}{\textit{Lab result anticipation: macro AUROC}} & \\
Thrombocytopenia & 0.964 {\scriptsize .962--.965} & 0.964 {\scriptsize .962--.965} & \textbf{0.979} {\scriptsize .978--.979} & 0.964 {\scriptsize .962--.966} \\
Hyperkalemia & 0.873 {\scriptsize .867--.879} & 0.871 {\scriptsize .865--.877} & \textbf{0.888} {\scriptsize .882--.894} & 0.874 {\scriptsize .868--.880} \\
Hypoglycemia & 0.819 {\scriptsize .811--.826} & 0.817 {\scriptsize .809--.824} & \textbf{0.869} {\scriptsize .864--.875} & 0.818 {\scriptsize .810--.825} \\
Hyponatremia & 0.928 {\scriptsize .925--.930} & 0.929 {\scriptsize .926--.931} & 0.924 {\scriptsize .921--.928} & \textbf{0.930} {\scriptsize .927--.932} \\
Anemia & 0.937 {\scriptsize .936--.938} & 0.936 {\scriptsize .935--.938} & \textbf{0.938} {\scriptsize .936--.939} & \textbf{0.938} {\scriptsize .937--.939} \\[2pt]
Mean & 0.904 {\scriptsize .902--.906} & 0.903 {\scriptsize .901--.905} & \textbf{0.920} {\scriptsize .918--.921} & 0.905 {\scriptsize .903--.907} \\
\bottomrule
\end{tabular}
\caption{Main comparison: clinical outcome AUROC per task, and macro one-vs-rest AUROC per lab forecasting and lab result anticipation task, with the mean over each task set; each with its 95\% patient-level bootstrap interval. Per row, the best value is in bold.}
\label{tab:main}
\end{table}

\subsection{Time to outcome}\label{app:time-to-event}

\begin{figure}[h]
\centering
\includegraphics[width=\textwidth]{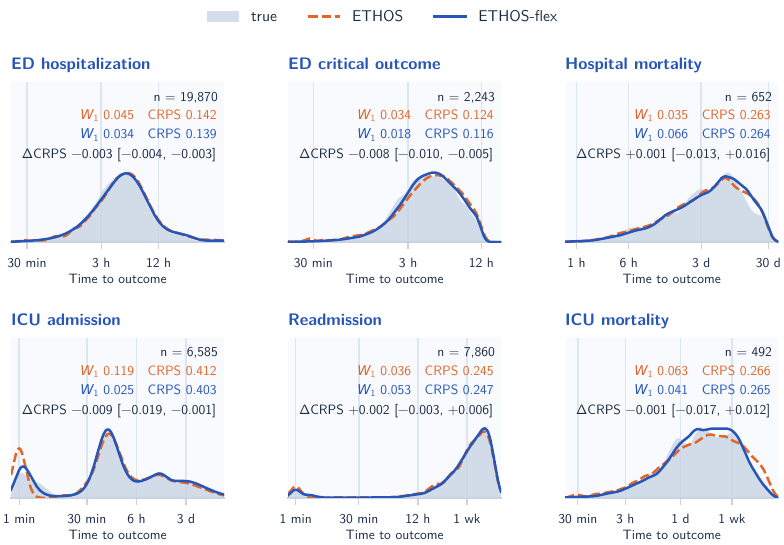}
\caption{Timing of the generated outcomes for ETHOS and \ethosflex{} over the positive samples of each task: the distribution of the true times to the outcome (grey) and of the times at which the trajectories reach it, on a log time axis. Times below one minute are set to one minute. Only positive samples whose true outcome lies within the generation horizon and that both models reach in at least two trajectories are included; $n$ per panel. Table~\ref{tab:time-crps} gives the share of positives each model reaches twice or more. $W_1$: 1-Wasserstein distance between each model's generated times and the true times, on $\log_{10}$ time. CRPS: mean fair CRPS of each sample's generated times against its true time, on $\log_{10}$ days. For both, lower is better. $\Delta$CRPS: \ethosflex{} minus ETHOS, with the 95\% interval of the paired difference over patient-level bootstrap resamples.}
\label{fig:time-to-event}
\end{figure}

Figure~\ref{fig:time-to-event} compares the times at which the trajectories of ETHOS and \ethosflex{} reach the outcome with the true times to the outcome. Both models closely reproduce the shape of the true distributions. To quantify the agreement, we compute the 1-Wasserstein distance $W_1$ between the generated and true times on a $\log_{10}$ scale, so that $W_1$ is measured in orders of magnitude. Each of a sample's $M$ reaching trajectories is weighted by $1/M$, so that every sample counts once, as among the true times. \ethosflex{} has the lower distance on four of the six tasks, ETHOS on hospital mortality and readmission. The largest difference occurs for ICU admission, where ETHOS places more mass within the first minutes than observed. The CRPS, which scores each sample's generated times against its own true time rather than comparing the pooled distributions, gives a similar picture: \ethosflex{} has the lower CRPS on ED hospitalization, ED critical outcome and ICU admission, and both models are within the uncertainty on the other three tasks.

\subsection{Calibration}\label{app:calibration}

\begin{figure}[h]
\centering
\includegraphics[width=\textwidth]{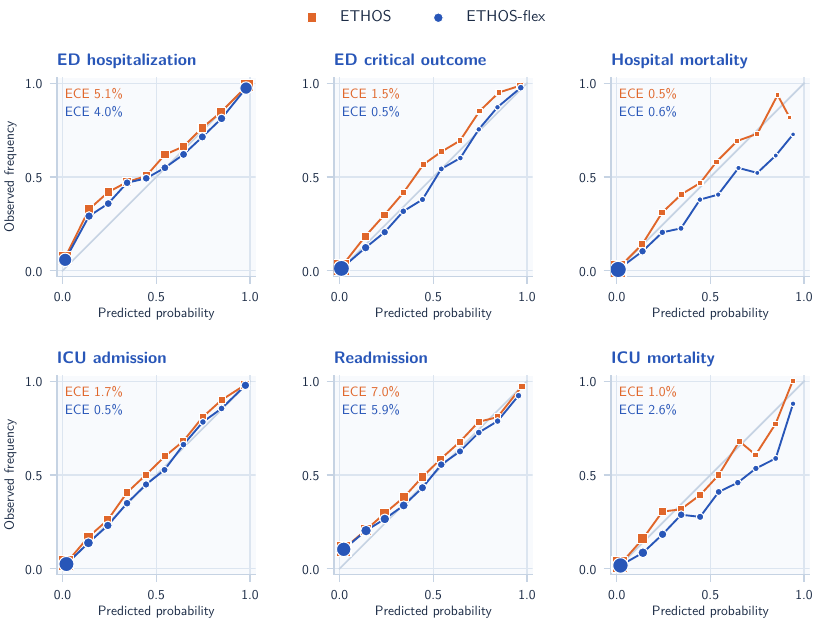}
\caption{Reliability diagrams of the clinical outcome tasks for ETHOS and \ethosflex{}. Point area is proportional to the share of samples in the bin.}
\label{fig:calibration}
\end{figure}

AUROC measures discrimination, not whether predicted probabilities can be read as risks. We therefore evaluate the calibration of the uncalibrated probabilities behind each task set (the share of trajectories reaching the outcome or class, and the predicted class probabilities for lab result anticipation) using the Brier score and the expected calibration error (ECE) over ten equal-width bins. For the multi-class laboratory tasks, the Brier score sums the squared error over classes, and the ECE is computed one-vs-rest and averaged over classes, as for the macro AUROC. \ethosflex{} is better calibrated than ETHOS on all three task sets, while \ethost{} stays close to ETHOS (Table~\ref{tab:calibration}). On the clinical outcomes, ETHOS underestimates risk over much of the probability range, whereas \ethosflex{} stays closer to the diagonal, except on the two mortality tasks, where it overestimates high risks (Figure~\ref{fig:calibration}).

\begin{table}[h]
\centering
\footnotesize
\setlength{\tabcolsep}{3pt}
\begin{tabular}{lcccccc}
\toprule
& \multicolumn{3}{c}{Brier score} & \multicolumn{3}{c}{ECE (\%)} \\
\cmidrule(lr){2-4}\cmidrule(lr){5-7}
& Outcome & Forecasting & Anticipation & Outcome & Forecasting & Anticipation \\
\midrule
ETHOS & 0.069 & 0.303 & 0.137 & 2.81 & 1.85 & 0.69 \\[4pt]
\ethost{} & \withci{0.069}{.0003 to .0009} & \withci{0.302}{$-$.0046 to .0029} & \withci{0.137}{$-$.0000 to .0002} & \withci{2.90}{0.01 to 0.19} & \withci{1.90}{$-$0.28 to 0.25} & \withci{0.73}{0.03 to 0.06} \\
\ethosflex{} & \withci{0.068}{$-$.0015 to $-$.0005} & \withci{0.246}{$-$.0647 to $-$.0493} & \withci{0.127}{$-$.0115 to $-$.0096} & \withci{2.35}{$-$0.66 to $-$0.23} & \withci{1.48}{$-$0.68 to $-$0.06} & \withci{0.64}{$-$0.10 to $-$0.00} \\
\bottomrule
\end{tabular}
\caption{Calibration of the main comparison's models without recalibration, averaged over the tasks of each set; lower is better. For the laboratory tasks, the Brier score is summed over classes and the ECE averaged one-vs-rest over classes. Below each Brier score and ECE of \ethost{} and \ethosflex{}, the 95\% interval of its paired difference from ETHOS over the same resamples of the test patients.}
\label{tab:calibration}
\end{table}

\clearpage
\section{Design choices from prior work}\label{app:design-choices}

Beyond the overall layout and the representation of time and values, generative EHR models make a number of smaller design choices. We examine these choices one at a time, replacing individual components of \ethosflex{} with alternatives used in prior work. The alternatives cover the time and value inputs, the distributions used to generate times and values, and the ordering of the outputs.

To reduce computational cost, all models in this section, including the \ethosflex{} reference, use a width of 256 instead of 512 and are trained for at most 100,000 optimizer steps, rather than 200,000. We also halve the learning-rate warmup and cosine-decay schedules to 2,500 and 50,000 steps, respectively. All other training and inference settings follow Section~\ref{sec:experiments}. In addition to AUROC, we report the temporal fidelity of generated outcomes using CRPS, as in Section~\ref{sec:time-experiment}. For each alternative, we compute its paired difference from the reference on the same bootstrap resamples (Appendix~\ref{app:data}). We test these differences against zero using their bootstrap standard errors and apply a Holm correction across the 12 alternatives within each metric. Since each model is trained with a single seed, these tests account for variation in the sampled test patients, but not variation across training runs. Full results are reported in Table~\ref{tab:design-choices}. No alternative improves significantly on the reference in any metric, and none changes lab forecasting AUROC significantly.

\paragraph{Time input.}
We replace RoPE over event times with a sinusoidal encoding of age added to the input embedding, as used in Delphi-2M and SurvivEHR. This alternative reduces outcome AUROC by 0.014 and lab result anticipation AUROC by 0.006, while outcome-time CRPS increases by 0.016.

\paragraph{Value input.}
We consider three alternatives that inject a function of the per-code standardized value into the input embedding. The first, used in ESGPT, scales the code embedding directly by the standardized value. This reduces outcome AUROC by 0.013 and lab result anticipation AUROC by 0.002, while increasing CRPS by 0.006. A drawback of this approach is that the code embedding vanishes when the value equals the code-specific training mean, removing the code identity from the input.

The second alternative, following xVal \citep{golkar2023xval}, scales a separate number token rather than the code embedding. In a fused layout, this is equivalent to adding a shared direction scaled by the standardized value. This shared projection, also used by \citet{alattrach2025rethinking} and FlexTPP, performs comparably to the reference in AUROC, but increases CRPS by 0.006. The third alternative, used in SurvivEHR, scales a code-specific direction by the value; multivariateGPT similarly adds a code-specific function of the value. It performs comparably to the reference across all four metrics. Unlike the fixed encoding used by \ethosflex{}, all three alternatives require per-code normalization statistics estimated from the training cohort.

\paragraph{Time output.}
We examine four alternatives to the default time distribution. First, we remove the point mass at zero and model all gaps, including simultaneous events, using a flow over $\ln(\Delta t+\epsilon)$ as in FlexTPP, with $\epsilon=10^{-5}$ days. This reduces outcome AUROC by 0.011 and lab result anticipation AUROC by 0.005, while increasing CRPS by 0.015.

Second, we replace the spline flow with a mixture of eight log-normal components, as proposed by \citet{shchur2019intensity} and offered by ESGPT, while retaining the point mass at zero. As with the spline parameters, the mixture weights, locations, and scales are predicted by $\operatorname{MLP}_{\mathrm{time}}$ from the hidden state and the predicted code. AUROC changes by at most 0.002, but CRPS increases by 0.009.

The remaining two alternatives remove the dependence of the waiting-time distribution on the type of the next event. In Delphi-2M the waiting time is not conditioned on which event occurs next. Our first alternative follows this design while retaining the point mass and spline: the time distribution is predicted from the hidden state alone,
\[
[\operatorname{logit}\pi,\theta]
=\operatorname{MLP}_{\mathrm{time}}(h),
\]
and the code is still sampled first. The second alternative uses competing exponential waiting times, as in Delphi-2M. Each code has its own exponential waiting time, with its logit serving as the log rate; the next event is the one whose waiting time occurs first. The resulting gap is exponential with rate equal to the sum of the code-specific rates, tying the gap distribution directly to the code distribution rather than to a separate time network. We retain the point mass at zero in this alternative, whereas Delphi-2M masks simultaneous events in attention.

Neither alternative produces a measurable change in AUROC. However, CRPS increases by 0.019 when the time distribution is independent of the code and by 0.034 with competing exponentials. Thus, all four time-output alternatives worsen the temporal fidelity of generated outcomes, while only removing the point mass at zero also reduces AUROC.

\paragraph{Value output.}
We replace the spline distribution over the signed logarithm of the value with a Gaussian over the same signed logarithm; prior models place it on per-code standardized values instead. This reduces outcome AUROC by 0.009 and lab result anticipation AUROC by 0.008, while increasing CRPS by 0.007. Removing the conditioning of the value distribution on the time gap, as in SurvivEHR and ESGPT, by contrast has no measurable effect on any metric.

\paragraph{Time and value output.}
We replace the spline distributions for both the gap and the value with FlexTPP's spline, which in its implementation has a learned domain and affine tails. The value distribution remains defined over the signed logarithm of the value, as in \ethosflex{}. This change has no measurable effect on any of the four metrics.

\paragraph{Output order.}
\ethosflex{} predicts the code before the time gap, allowing the gap distribution to depend on the type of event being generated. FlexTPP, like most temporal point processes, uses the reverse order. In this alternative, the point mass and spline parameters for the gap are predicted from the hidden state alone, $[\operatorname{logit}\pi,\theta]=\operatorname{MLP}_{\mathrm{time}}(h)$, as in the code-independent time output above, and the code is then sampled conditional on the generated gap. Specifically, we add a learned projection of the gap's sinusoidal encoding to the hidden state:
\begin{equation}
p(c\mid\Delta t,h)
=\operatorname{softmax}_{c}\!\left(
E[c]^\top W_c
\bigl(h+W_\tau\,\tau(\Delta t)\bigr)
\right).
\end{equation}
The value remains conditioned on both the code and the gap. Reversing the output order changes AUROC by at most 0.001, but increases CRPS by 0.011.

\begin{table}[tbp]
\centering
\footnotesize
\setlength{\tabcolsep}{3pt}
\renewcommand{\arraystretch}{1.15}
\begin{tabular}{>{\raggedright\arraybackslash}p{4.3cm}>{\scriptsize\raggedright\arraybackslash}p{3.7cm}cccc}
\toprule
& & Outcome & \multicolumn{2}{c}{Laboratory macro AUROC} & Outcome time \\
\cmidrule(lr){4-5}
Change from \ethosflex{} & \footnotesize Used by & AUROC (MC) & Forecasting & Anticipation & CRPS ($\downarrow$) \\
\midrule
\ethosflex{} (reference) &  & \withci{0.890}{.886--.894} & \withci{0.939}{.933--.944} & \withci{0.911}{.909--.913} & \withci{0.256}{.249--.263} \\
\midrule
\multicolumn{6}{l}{\textit{Time input}} \\
Sinusoidal encoding of the age added to the embedding, instead of RoPE & \citealp{shmatko2025delphi,gadd2026survivehr} & \withci{$-$0.014}{$-$.017 to $-$.012} & \withci{$-$0.001$^\dagger$}{$-$.005 to $+$.003} & \withci{$-$0.006}{$-$.006 to $-$.005} & \withci{$+$0.016}{$+$.012 to $+$.021} \\
\midrule
\multicolumn{6}{l}{\textit{Value input}} \\
Shared linear projection of the standardized value added to the code embedding & \citealp{alattrach2025rethinking,golkar2023xval,draxler2025flextpp} & \withci{$-$0.002$^\dagger$}{$-$.004 to .000} & \withci{$-$0.002$^\dagger$}{$-$.005 to $+$.001} & \withci{$-$0.001$^\dagger$}{$-$.001 to .000} & \withci{$+$0.006}{$+$.003 to $+$.010} \\
Code-specific vector scaled by the standardized value added to the code embedding & \citealp{gadd2026survivehr,loza2025multivariategpt} & \withci{$-$0.003$^\dagger$}{$-$.005 to $-$.001} & \withci{0.000$^\dagger$}{$-$.003 to $+$.002} & \withci{0.000$^\dagger$}{$-$.001 to $+$.001} & \withci{$+$0.002$^\dagger$}{$-$.002 to $+$.006} \\
Code embedding scaled by the standardized value & \citealp{mcdermott2023esgpt} & \withci{$-$0.013}{$-$.016 to $-$.010} & \withci{$-$0.003$^\dagger$}{$-$.006 to $-$.001} & \withci{$-$0.002}{$-$.003 to $-$.001} & \withci{$+$0.006}{$+$.002 to $+$.010} \\
\midrule
\multicolumn{6}{l}{\textit{Time output}} \\
No point mass at zero: every gap modeled by the flow over $\ln(\Delta t+\epsilon)$ & \citealp{draxler2025flextpp} & \withci{$-$0.011}{$-$.013 to $-$.008} & \withci{$-$0.003$^\dagger$}{$-$.005 to .000} & \withci{$-$0.005}{$-$.006 to $-$.004} & \withci{$+$0.015}{$+$.011 to $+$.019} \\
Log-normal mixture over the gap, instead of the spline flow & \citealp{shchur2019intensity,mcdermott2023esgpt} & \withci{$-$0.002$^\dagger$}{$-$.004 to $+$.001} & \withci{$-$0.002$^\dagger$}{$-$.004 to $+$.001} & \withci{$+$0.001$^\dagger$}{.000 to $+$.002} & \withci{$+$0.009}{$+$.005 to $+$.013} \\
Gap not conditioned on the code & \citealp{shchur2019intensity,shmatko2025delphi} & \withci{$-$0.001$^\dagger$}{$-$.003 to $+$.001} & \withci{0.000$^\dagger$}{$-$.002 to $+$.002} & \withci{0.000$^\dagger$}{$-$.001 to $+$.001} & \withci{$+$0.019}{$+$.015 to $+$.023} \\
Competing exponentials: gap rate tied to the code logits, not conditioned on the code & \citealp{shmatko2025delphi} & \withci{$-$0.002$^\dagger$}{$-$.004 to .000} & \withci{0.000$^\dagger$}{$-$.002 to $+$.002} & \withci{$-$0.001$^\dagger$}{$-$.002 to .000} & \withci{$+$0.034}{$+$.030 to $+$.037} \\
\midrule
\multicolumn{6}{l}{\textit{Value output}} \\
Gaussian over the signed log of the value, instead of the spline & \citealp{gadd2026survivehr,loza2025multivariategpt,mcdermott2023esgpt} & \withci{$-$0.009}{$-$.011 to $-$.006} & \withci{$-$0.003$^\dagger$}{$-$.006 to $-$.001} & \withci{$-$0.008}{$-$.010 to $-$.007} & \withci{$+$0.007}{$+$.004 to $+$.012} \\
Value not conditioned on the gap & \citealp{gadd2026survivehr,mcdermott2023esgpt} & \withci{$-$0.001$^\dagger$}{$-$.004 to $+$.001} & \withci{$+$0.001$^\dagger$}{$-$.001 to $+$.003} & \withci{$-$0.001$^\dagger$}{$-$.002 to .000} & \withci{$+$0.003$^\dagger$}{.000 to $+$.007} \\
\midrule
\multicolumn{6}{l}{\textit{Time and value output}} \\
FlexTPP's spline, with learned domain and affine tails, for gap and value & \citealp{draxler2025flextpp} & \withci{$-$0.001$^\dagger$}{$-$.003 to $+$.001} & \withci{$+$0.001$^\dagger$}{$-$.002 to $+$.003} & \withci{0.000$^\dagger$}{$-$.001 to $+$.001} & \withci{$+$0.003$^\dagger$}{$-$.001 to $+$.007} \\
\midrule
\multicolumn{6}{l}{\textit{Output order}} \\
Gap predicted before the code & \citealp{draxler2025flextpp,loza2025multivariategpt,kang2026timeconditioned} & \withci{$-$0.001$^\dagger$}{$-$.003 to $+$.001} & \withci{0.000$^\dagger$}{$-$.002 to $+$.003} & \withci{$-$0.001$^\dagger$}{$-$.002 to .000} & \withci{$+$0.011}{$+$.007 to $+$.015} \\
\bottomrule
\end{tabular}
\caption{Design choices from prior work, each replacing one component of \ethosflex{}, at width 256. The reference row reports absolute performance; all other rows report paired differences from the reference. Outcome AUROC is averaged over the six clinical outcome tasks. Forecasting and Anticipation are the mean macro AUROCs over the laboratory forecasting and lab result anticipation tasks, respectively. The intervals below each estimate are 95\% patient-level bootstrap intervals. Outcome-time CRPS measures the CRPS of generated times to outcome on the $\log_{10}$-days scale, averaged over the six outcome tasks and evaluated on positive samples for which all models reach the outcome in at least two trajectories (Section~\ref{sec:time-experiment}); lower values indicate better temporal fidelity. $^\dagger$ indicates that the difference is not significant at the 5\% level after Holm correction across the 12 alternatives of the corresponding metric.}
\label{tab:design-choices}
\end{table}

\clearpage
\section{Task-level results of the controlled experiments}\label{app:controlled}

\begin{figure}[h]
\centering
\includegraphics{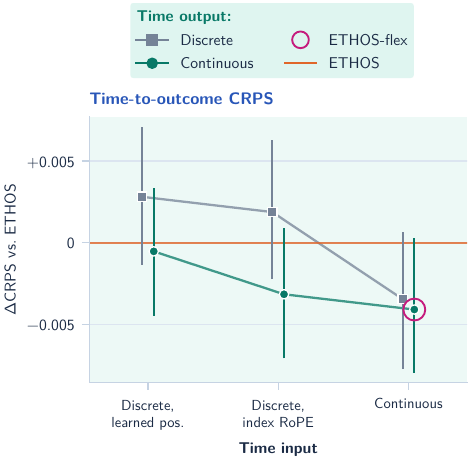}
\caption{Temporal fidelity of the time experiment: paired difference from ETHOS (orange line) in the fair CRPS of the generated $\log_{10}$ times to the outcome (lower is better), averaged over the six clinical outcome tasks, against the time input, one line per time output; the ringed point is \ethosflex{}. Computed on the positives that every variant reaches in at least two trajectories (Table~\ref{tab:time-crps}). Error bars are 95\% patient-level bootstrap intervals of the paired difference.}
\label{fig:time-crps}
\end{figure}

Tables~\ref{tab:controlled-outcomes}--\ref{tab:controlled-ehrshot} give the task-level results of the value, time and layout experiments (Figure~\ref{fig:controlled}), one table per task set, with the mean over each task set and 95\% patient-level bootstrap intervals. Figure~\ref{fig:time-crps} gives the temporal fidelity of the time experiment averaged over the outcome tasks, and Table~\ref{tab:time-crps} gives it per task, together with the positive samples it is computed on.

\begin{table}[p]
\centering
\footnotesize
\setlength{\tabcolsep}{2.4pt}
\begin{tabular}{llccccccc}
\toprule
& & ED & ED & Hospital & ICU & & ICU & \\
\multicolumn{2}{l}{Variant} & hosp. & critical & mortality & admission & Readmission & mortality & Mean \\
\midrule
\multicolumn{9}{l}{\textit{Value experiment: value input, value output}} \\
\multirow{3}{*}{None} & No output & \withci{0.939}{.936--.942} & \withci{0.928}{.922--.934} & \withci{0.905}{.893--.916} & \withci{0.925}{.922--.929} & \withci{0.762}{.754--.769} & \withci{0.866}{.849--.882} & \withci{0.887}{.883--.892} \\
 & Decile output & \withci{0.947}{.944--.949} & \withci{0.933}{.928--.938} & \withci{0.906}{.896--.915} & \withci{0.915}{.911--.919} & \withci{0.764}{.756--.771} & \withci{0.847}{.831--.864} & \withci{0.885}{.881--.889} \\
 & Continuous output & \withci{0.942}{.939--.945} & \withci{0.936}{.931--.941} & \withci{0.906}{.895--.916} & \withci{0.917}{.913--.921} & \withci{\textbf{0.766}}{.758--.773} & \withci{0.849}{.831--.867} & \withci{0.886}{.882--.890} \\
\cmidrule(lr){1-9}
\multirow{2}{*}{Discrete decile} & Decile output & \withci{\textbf{0.948}}{.945--.950} & \withci{0.940}{.935--.946} & \withci{0.929}{.919--.938} & \withci{\textbf{0.930}}{.927--.934} & \withci{\textbf{0.766}}{.758--.773} & \withci{\textbf{0.897}}{.883--.911} & \withci{\textbf{0.902}}{.898--.905} \\
 & Continuous output & \withci{0.945}{.942--.947} & \withci{0.938}{.933--.944} & \withci{\textbf{0.939}}{.932--.947} & \withci{0.927}{.924--.931} & \withci{0.765}{.757--.773} & \withci{0.890}{.876--.905} & \withci{0.901}{.897--.904} \\
\cmidrule(lr){1-9}
\multirow{2}{*}{Continuous value} & Decile output & \withci{0.943}{.940--.945} & \withci{0.925}{.918--.932} & \withci{0.909}{.898--.920} & \withci{\textbf{0.930}}{.926--.933} & \withci{\textbf{0.766}}{.758--.773} & \withci{0.881}{.864--.896} & \withci{0.892}{.888--.896} \\
 & Continuous output & \withci{0.942}{.939--.944} & \withci{\textbf{0.941}}{.936--.946} & \withci{0.935}{.925--.943} & \withci{0.929}{.926--.933} & \withci{0.763}{.755--.770} & \withci{0.887}{.872--.902} & \withci{0.899}{.895--.903} \\
\midrule
\multicolumn{9}{l}{\textit{Time experiment: time input, time output}} \\
\multirow{2}{*}{Discrete, learned pos.} & Discrete output & \withci{0.939}{.936--.942} & \withci{0.938}{.933--.943} & \withci{0.924}{.913--.933} & \withci{\textbf{0.930}}{.926--.933} & \withci{0.759}{.752--.767} & \withci{0.889}{.875--.903} & \withci{0.896}{.893--.900} \\
 & Continuous output & \withci{0.940}{.937--.943} & \withci{0.938}{.932--.943} & \withci{0.921}{.910--.931} & \withci{0.929}{.925--.933} & \withci{0.758}{.750--.765} & \withci{0.883}{.866--.899} & \withci{0.895}{.890--.899} \\
\cmidrule(lr){1-9}
\multirow{2}{*}{Discrete, index RoPE} & Discrete output & \withci{0.932}{.929--.935} & \withci{0.933}{.927--.939} & \withci{0.929}{.919--.938} & \withci{\textbf{0.930}}{.926--.933} & \withci{0.758}{.750--.765} & \withci{\textbf{0.892}}{.878--.906} & \withci{0.895}{.892--.899} \\
 & Continuous output & \withci{0.940}{.937--.943} & \withci{0.941}{.935--.946} & \withci{0.933}{.924--.941} & \withci{\textbf{0.930}}{.927--.934} & \withci{0.765}{.757--.773} & \withci{0.883}{.869--.898} & \withci{0.899}{.895--.902} \\
\cmidrule(lr){1-9}
\multirow{2}{*}{Continuous} & Discrete output & \withci{\textbf{0.950}}{.948--.953} & \withci{\textbf{0.943}}{.938--.948} & \withci{0.925}{.914--.936} & \withci{\textbf{0.930}}{.926--.933} & \withci{\textbf{0.772}}{.765--.780} & \withci{\textbf{0.892}}{.877--.906} & \withci{\textbf{0.902}}{.898--.906} \\
 & Continuous output & \withci{0.942}{.939--.944} & \withci{0.941}{.936--.946} & \withci{\textbf{0.935}}{.925--.943} & \withci{0.929}{.926--.933} & \withci{0.763}{.755--.770} & \withci{0.887}{.872--.902} & \withci{0.899}{.895--.903} \\
\midrule
\multicolumn{9}{l}{\textit{Layout experiment: representation of time and values, event layout}} \\
\multirow{3}{*}{Discrete} & Factorized & \withci{0.930}{.927--.933} & \withci{0.926}{.920--.933} & \withci{0.906}{.893--.917} & \withci{0.927}{.923--.931} & \withci{0.756}{.748--.763} & \withci{0.879}{.863--.894} & \withci{0.887}{.883--.891} \\
 & Fused, history matched & \withci{0.938}{.935--.941} & \withci{0.935}{.929--.941} & \withci{0.923}{.914--.933} & \withci{\textbf{0.930}}{.926--.934} & \withci{0.757}{.749--.765} & \withci{0.885}{.870--.900} & \withci{0.895}{.891--.898} \\
 & Fused, full history & \withci{0.940}{.938--.943} & \withci{0.935}{.930--.941} & \withci{0.924}{.913--.934} & \withci{0.929}{.925--.933} & \withci{0.761}{.753--.768} & \withci{\textbf{0.893}}{.879--.907} & \withci{0.897}{.893--.901} \\
\cmidrule(lr){1-9}
\multirow{3}{*}{Continuous} & Factorized & \withci{0.926}{.923--.930} & \withci{0.932}{.926--.938} & \withci{0.903}{.893--.912} & \withci{0.904}{.900--.909} & \withci{0.733}{.726--.741} & \withci{0.741}{.716--.762} & \withci{0.857}{.851--.862} \\
 & Fused, history matched & \withci{\textbf{0.948}}{.946--.951} & \withci{\textbf{0.945}}{.940--.949} & \withci{0.924}{.914--.934} & \withci{0.929}{.925--.933} & \withci{\textbf{0.768}}{.760--.775} & \withci{0.889}{.875--.904} & \withci{\textbf{0.901}}{.897--.904} \\
 & Fused, full history & \withci{0.942}{.939--.944} & \withci{0.941}{.936--.946} & \withci{\textbf{0.935}}{.925--.943} & \withci{0.929}{.926--.933} & \withci{0.763}{.755--.770} & \withci{0.887}{.872--.902} & \withci{0.899}{.895--.903} \\
\bottomrule
\end{tabular}
\caption{Controlled experiments: clinical outcome AUROC (MC) per task, and its mean over the tasks, each with its 95\% patient-level bootstrap interval, for the value, time and layout experiments (Figure~\ref{fig:controlled}a--c). The best value of each experiment is in bold. The laboratory tables (Tables~\ref{tab:controlled-genhpf} and~\ref{tab:controlled-ehrshot}) leave out the value variant without a value output, which cannot answer these tasks.}
\label{tab:controlled-outcomes}
\end{table}

\begin{table}[p]
\centering
\footnotesize
\setlength{\tabcolsep}{3pt}
\begin{tabular}{llccccc}
\toprule
\multicolumn{2}{l}{Variant} & Creatinine & Bilirubin & Platelets & White blood cells & Mean \\
\midrule
\multicolumn{7}{l}{\textit{Value experiment: value input, value output}} \\
\multirow{2}{*}{None} & Decile output & \withci{0.856}{.846--.865} & \withci{0.818}{.798--.836} & \withci{0.826}{.801--.845} & \withci{0.739}{.720--.758} & \withci{0.810}{.800--.819} \\
 & Continuous output & \withci{0.866}{.856--.876} & \withci{0.811}{.787--.834} & \withci{0.837}{.816--.854} & \withci{0.754}{.735--.773} & \withci{0.817}{.807--.827} \\
\cmidrule(lr){1-7}
\multirow{2}{*}{Discrete decile} & Decile output & \withci{0.940}{.934--.944} & \withci{0.890}{.876--.904} & \withci{0.939}{.924--.950} & \withci{0.911}{.899--.921} & \withci{0.920}{.914--.926} \\
 & Continuous output & \withci{0.959}{.954--.963} & \withci{0.897}{.882--.911} & \withci{0.948}{.927--.961} & \withci{0.912}{.901--.921} & \withci{0.929}{.922--.935} \\
\cmidrule(lr){1-7}
\multirow{2}{*}{Continuous value} & Decile output & \withci{0.939}{.934--.944} & \withci{0.893}{.879--.907} & \withci{0.951}{.945--.955} & \withci{0.912}{.901--.921} & \withci{0.924}{.919--.928} \\
 & Continuous output & \withci{\textbf{0.972}}{.968--.975} & \withci{\textbf{0.937}}{.924--.950} & \withci{\textbf{0.958}}{.943--.968} & \withci{\textbf{0.913}}{.901--.923} & \withci{\textbf{0.945}}{.939--.950} \\
\midrule
\multicolumn{7}{l}{\textit{Time experiment: time input, time output}} \\
\multirow{2}{*}{Discrete, learned pos.} & Discrete output & \withci{0.970}{.966--.973} & \withci{0.936}{.922--.948} & \withci{0.959}{.944--.968} & \withci{0.911}{.899--.921} & \withci{0.944}{.938--.949} \\
 & Continuous output & \withci{0.969}{.965--.973} & \withci{0.939}{.927--.950} & \withci{\textbf{0.961}}{.946--.969} & \withci{0.914}{.903--.923} & \withci{0.945}{.940--.951} \\
\cmidrule(lr){1-7}
\multirow{2}{*}{Discrete, index RoPE} & Discrete output & \withci{0.969}{.965--.973} & \withci{0.941}{.928--.953} & \withci{0.958}{.943--.967} & \withci{0.913}{.901--.923} & \withci{0.945}{.940--.950} \\
 & Continuous output & \withci{0.971}{.966--.974} & \withci{\textbf{0.942}}{.929--.955} & \withci{0.959}{.945--.968} & \withci{\textbf{0.915}}{.904--.924} & \withci{\textbf{0.947}}{.941--.952} \\
\cmidrule(lr){1-7}
\multirow{2}{*}{Continuous} & Discrete output & \withci{0.970}{.966--.974} & \withci{\textbf{0.942}}{.931--.952} & \withci{0.960}{.945--.968} & \withci{0.914}{.903--.923} & \withci{0.946}{.941--.951} \\
 & Continuous output & \withci{\textbf{0.972}}{.968--.975} & \withci{0.937}{.924--.950} & \withci{0.958}{.943--.968} & \withci{0.913}{.901--.923} & \withci{0.945}{.939--.950} \\
\midrule
\multicolumn{7}{l}{\textit{Layout experiment: representation of time and values, event layout}} \\
\multirow{3}{*}{Discrete} & Factorized & \withci{0.938}{.933--.943} & \withci{0.890}{.876--.903} & \withci{0.930}{.911--.945} & \withci{0.906}{.894--.916} & \withci{0.916}{.909--.922} \\
 & Fused, history matched & \withci{0.939}{.934--.944} & \withci{0.883}{.867--.897} & \withci{0.944}{.938--.950} & \withci{0.911}{.899--.920} & \withci{0.919}{.914--.924} \\
 & Fused, full history & \withci{0.937}{.932--.942} & \withci{0.891}{.878--.905} & \withci{0.937}{.922--.948} & \withci{0.908}{.896--.918} & \withci{0.918}{.912--.924} \\
\cmidrule(lr){1-7}
\multirow{3}{*}{Continuous} & Factorized & \withci{0.947}{.940--.954} & \withci{0.915}{.900--.929} & \withci{0.940}{.924--.951} & \withci{0.881}{.866--.894} & \withci{0.921}{.914--.927} \\
 & Fused, history matched & \withci{0.969}{.965--.974} & \withci{0.935}{.921--.948} & \withci{\textbf{0.964}}{.959--.968} & \withci{0.911}{.900--.921} & \withci{\textbf{0.945}}{.940--.949} \\
 & Fused, full history & \withci{\textbf{0.972}}{.968--.975} & \withci{\textbf{0.937}}{.924--.950} & \withci{0.958}{.943--.968} & \withci{\textbf{0.913}}{.901--.923} & \withci{\textbf{0.945}}{.939--.950} \\
\bottomrule
\end{tabular}
\caption{Controlled experiments: macro one-vs-rest AUROC per lab forecasting task, and its mean over the tasks, each with its 95\% patient-level bootstrap interval, for the value, time and layout experiments (Figure~\ref{fig:controlled}a--c). The best value of each experiment is in bold.}
\label{tab:controlled-genhpf}
\end{table}

\begin{table}[p]
\centering
\footnotesize
\setlength{\tabcolsep}{3pt}
\begin{tabular}{llcccccc}
\toprule
& & Thrombo- & Hyper- & Hypo- & Hypo- & & \\
\multicolumn{2}{l}{Variant} & cytopenia & kalemia & glycemia & natremia & Anemia & Mean \\
\midrule
\multicolumn{8}{l}{\textit{Value experiment: value input, value output}} \\
\multirow{2}{*}{None} & Decile output & \withci{0.868}{.863--.873} & \withci{0.826}{.819--.833} & \withci{0.686}{.675--.698} & \withci{0.837}{.831--.843} & \withci{0.836}{.832--.839} & \withci{0.811}{.807--.814} \\
 & Continuous output & \withci{0.870}{.864--.876} & \withci{0.864}{.859--.870} & \withci{0.773}{.762--.782} & \withci{0.843}{.837--.849} & \withci{0.836}{.833--.839} & \withci{0.837}{.834--.840} \\
\cmidrule(lr){1-8}
\multirow{2}{*}{Discrete decile} & Decile output & \withci{0.964}{.962--.966} & \withci{0.869}{.864--.875} & \withci{0.814}{.806--.822} & \withci{0.929}{.926--.931} & \withci{0.935}{.934--.936} & \withci{0.902}{.900--.904} \\
 & Continuous output & \withci{0.972}{.971--.973} & \withci{\textbf{0.889}}{.884--.895} & \withci{\textbf{0.869}}{.863--.874} & \withci{\textbf{0.931}}{.928--.934} & \withci{\textbf{0.938}}{.937--.939} & \withci{\textbf{0.920}}{.918--.921} \\
\cmidrule(lr){1-8}
\multirow{2}{*}{Continuous value} & Decile output & \withci{0.966}{.964--.968} & \withci{0.836}{.829--.842} & \withci{0.812}{.804--.820} & \withci{0.914}{.910--.918} & \withci{0.933}{.932--.934} & \withci{0.892}{.890--.894} \\
 & Continuous output & \withci{\textbf{0.979}}{.978--.979} & \withci{0.888}{.882--.894} & \withci{\textbf{0.869}}{.864--.875} & \withci{0.924}{.921--.928} & \withci{\textbf{0.938}}{.936--.939} & \withci{\textbf{0.920}}{.918--.921} \\
\midrule
\multicolumn{8}{l}{\textit{Time experiment: time input, time output}} \\
\multirow{2}{*}{Discrete, learned pos.} & Discrete output & \withci{0.978}{.978--.979} & \withci{0.887}{.881--.892} & \withci{0.869}{.863--.875} & \withci{0.924}{.920--.927} & \withci{0.937}{.936--.938} & \withci{0.919}{.917--.921} \\
 & Continuous output & \withci{0.978}{.978--.979} & \withci{0.885}{.879--.891} & \withci{0.868}{.862--.873} & \withci{0.924}{.919--.927} & \withci{0.937}{.935--.938} & \withci{0.918}{.916--.920} \\
\cmidrule(lr){1-8}
\multirow{2}{*}{Discrete, index RoPE} & Discrete output & \withci{0.978}{.978--.979} & \withci{\textbf{0.888}}{.883--.894} & \withci{0.868}{.863--.874} & \withci{0.925}{.921--.928} & \withci{0.937}{.936--.938} & \withci{0.919}{.917--.921} \\
 & Continuous output & \withci{0.978}{.978--.979} & \withci{\textbf{0.888}}{.882--.894} & \withci{0.870}{.864--.875} & \withci{0.924}{.921--.928} & \withci{0.937}{.936--.939} & \withci{\textbf{0.920}}{.917--.921} \\
\cmidrule(lr){1-8}
\multirow{2}{*}{Continuous} & Discrete output & \withci{\textbf{0.979}}{.978--.979} & \withci{\textbf{0.888}}{.882--.894} & \withci{\textbf{0.872}}{.866--.877} & \withci{\textbf{0.927}}{.923--.930} & \withci{\textbf{0.938}}{.936--.939} & \withci{\textbf{0.920}}{.919--.922} \\
 & Continuous output & \withci{\textbf{0.979}}{.978--.979} & \withci{\textbf{0.888}}{.882--.894} & \withci{0.869}{.864--.875} & \withci{0.924}{.921--.928} & \withci{\textbf{0.938}}{.936--.939} & \withci{\textbf{0.920}}{.918--.921} \\
\midrule
\multicolumn{8}{l}{\textit{Layout experiment: representation of time and values, event layout}} \\
\multirow{3}{*}{Discrete} & Factorized & \withci{0.964}{.962--.965} & \withci{0.870}{.864--.876} & \withci{0.818}{.811--.826} & \withci{\textbf{0.929}}{.926--.931} & \withci{0.936}{.935--.937} & \withci{0.903}{.901--.905} \\
 & Fused, history matched & \withci{0.964}{.962--.965} & \withci{0.869}{.863--.875} & \withci{0.811}{.803--.819} & \withci{\textbf{0.929}}{.926--.931} & \withci{0.935}{.934--.936} & \withci{0.901}{.899--.903} \\
 & Fused, full history & \withci{0.964}{.962--.965} & \withci{0.869}{.863--.875} & \withci{0.812}{.804--.820} & \withci{\textbf{0.929}}{.926--.932} & \withci{0.936}{.935--.937} & \withci{0.902}{.900--.904} \\
\cmidrule(lr){1-8}
\multirow{3}{*}{Continuous} & Factorized & \withci{\textbf{0.979}}{.978--.979} & \withci{0.887}{.881--.893} & \withci{\textbf{0.871}}{.865--.876} & \withci{0.923}{.919--.926} & \withci{\textbf{0.938}}{.937--.939} & \withci{0.919}{.918--.921} \\
 & Fused, history matched & \withci{\textbf{0.979}}{.978--.979} & \withci{\textbf{0.891}}{.885--.896} & \withci{0.870}{.864--.875} & \withci{0.924}{.920--.927} & \withci{0.937}{.936--.939} & \withci{\textbf{0.920}}{.918--.922} \\
 & Fused, full history & \withci{\textbf{0.979}}{.978--.979} & \withci{0.888}{.882--.894} & \withci{0.869}{.864--.875} & \withci{0.924}{.921--.928} & \withci{\textbf{0.938}}{.936--.939} & \withci{\textbf{0.920}}{.918--.921} \\
\bottomrule
\end{tabular}
\caption{Controlled experiments: macro one-vs-rest AUROC per lab result anticipation task, and its mean over the tasks, each with its 95\% patient-level bootstrap interval, for the value, time and layout experiments (Figure~\ref{fig:controlled}a--c). The best value of each experiment is in bold.}
\label{tab:controlled-ehrshot}
\end{table}

\begin{table}[p]
\centering
\footnotesize
\setlength{\tabcolsep}{3pt}
\newcommand{\pending}{{\scriptsize\textcolor{gray}{pending}}}
\begin{tabular}{llccccccc}
\toprule
& & ED & ED & Hospital & ICU & & ICU & \\
\multicolumn{2}{l}{} & hosp. & critical & mortality & admission & Readmission & mortality & Mean \\
\midrule
\multicolumn{9}{l}{\textit{Positive samples}} \\
\multicolumn{2}{l}{With true outcome within the horizon} & 20,276 & 2,490 & 792 & 6,782 & 9,224 & 528 & -- \\
\multicolumn{2}{l}{Reached by every model twice or more (scored)} & 19,530 & 2,155 & 595 & 6,474 & 7,373 & 472 & -- \\
\midrule
\multicolumn{9}{l}{\textit{Share of positives within the horizon that the model reaches twice or more (\%)}} \\
\multicolumn{2}{l}{ETHOS} & 98.6 & 91.2 & 84.3 & 97.9 & 88.2 & 94.9 & 92.5 \\
\multirow{2}{*}{Discrete, learned pos.} & Discrete output & 98.7 & 94.3 & 88.9 & 98.3 & 87.7 & 95.1 & 93.8 \\
  & Continuous output & 99.2 & 94.6 & 87.1 & 98.6 & 88.3 & 94.1 & 93.6 \\
\multirow{2}{*}{Discrete, index RoPE} & Discrete output & 97.5 & 93.2 & 90.8 & 98.5 & 86.1 & 97.3 & 93.9 \\
  & Continuous output & 99.0 & 95.1 & 91.0 & 98.5 & 89.9 & 97.3 & 95.1 \\
\multirow{2}{*}{Continuous} & Discrete output & 99.5 & 95.1 & 88.9 & 98.5 & 92.9 & 95.5 & 95.1 \\
  & Continuous output & 98.8 & 95.2 & 92.0 & 98.4 & 89.3 & 96.4 & 95.0 \\
\midrule
\multicolumn{9}{l}{\textit{Trajectories reaching the outcome per scored sample (mean of 100)}} \\
\multicolumn{2}{l}{ETHOS} & 78.6 & 47.5 & 25.9 & 58.8 & 38.9 & 30.4 & 46.7 \\
\multirow{2}{*}{Discrete, learned pos.} & Discrete output & 79.1 & 53.4 & 31.5 & 61.2 & 39.1 & 35.4 & 50.0 \\
  & Continuous output & 80.0 & 52.6 & 28.4 & 61.0 & 38.7 & 33.6 & 49.0 \\
\multirow{2}{*}{Discrete, index RoPE} & Discrete output & 77.9 & 53.2 & 34.4 & 61.3 & 37.8 & 40.0 & 50.8 \\
  & Continuous output & 81.7 & 54.0 & 36.6 & 62.0 & 42.1 & 41.5 & 53.0 \\
\multirow{2}{*}{Continuous} & Discrete output & 83.2 & 53.2 & 32.9 & 60.9 & 43.9 & 34.2 & 51.4 \\
  & Continuous output & 81.9 & 56.5 & 38.6 & 62.0 & 42.4 & 43.5 & 54.2 \\
\midrule
\multicolumn{9}{l}{\textit{CRPS on $\log_{10}$ days ($\downarrow$)}} \\
\multicolumn{2}{l}{ETHOS} & 0.142 & 0.124 & 0.264 & 0.411 & 0.243 & 0.265 & 0.242 \\
\multirow{2}{*}{Discrete, learned pos.} & Discrete output & 0.142 & 0.121 & 0.274 & 0.415 & 0.245 & 0.269 & 0.244 \\
  & Continuous output & 0.144 & 0.120 & 0.259 & 0.406 & 0.247 & 0.269 & 0.241 \\
\multirow{2}{*}{Discrete, index RoPE} & Discrete output & 0.143 & 0.121 & 0.266 & 0.412 & 0.244 & 0.276 & 0.243 \\
  & Continuous output & 0.142 & 0.119 & 0.260 & 0.405 & 0.240 & 0.266 & 0.238 \\
\multirow{2}{*}{Continuous} & Discrete output & 0.137 & 0.118 & 0.260 & 0.408 & 0.242 & 0.264 & 0.238 \\
  & Continuous output & 0.138 & 0.116 & 0.263 & 0.401 & 0.242 & 0.264 & 0.238 \\
\bottomrule
\end{tabular}
\caption{Temporal fidelity of the time experiment (Section~\ref{sec:time-experiment}), by time input and time output, with ETHOS for reference. The continuous time input with the continuous output is \ethosflex{}. For each positive sample, the fair CRPS compares the times at which its trajectories reach the outcome with the true time. It is averaged over the scored samples, those that every model reaches within the horizon in at least two trajectories. For ED hospitalization, 57 of the 20,333 positives (Table~\ref{tab:task-counts}) have no admission within the horizon, as MIMIC-IV records their linked admission before the ED registration, inside the prompt.}
\label{tab:time-crps}
\end{table}

\end{document}